\documentclass[10pt,twocolumn,letterpaper]{article}

\usepackage{cvpr}              %
\usepackage{booktabs,multirow,makecell}
\usepackage{amssymb,pifont}
\usepackage{caption}
\usepackage{tabularx}
\usepackage{ragged2e}
\usepackage{cuted}
\usepackage{capt-of}
\usepackage{float}

\renewcommand{\paragraph}[1]{\vspace{.5em}\noindent\textbf{#1.}}

\usepackage[T1,OT1]{fontenc} %
\usepackage{longtable}       %
\definecolor{promptcodebg}{HTML}{F3F3F3}
\newcommand{\ptok}[1]{\leavevmode{\fontfamily{txtt}\selectfont\frenchspacing #1}}
\newcommand{\promptsection}[2]{\noindent{\bfseries #1\hspace{0.6em}#2}\par\nobreak\vspace{1.5pt}}
\newcommand{\promptsubsection}[2]{\noindent{\bfseries\itshape #1\hspace{0.5em}#2}\par\nobreak\vspace{0.5pt}}
\newlist{promptitemize}{itemize}{3}
\setlist[promptitemize]{leftmargin=1.25em, itemsep=0.3pt, topsep=0.5pt, parsep=0pt, partopsep=0pt}
\setlist[promptitemize,1]{label=\textbullet}
\setlist[promptitemize,2]{label=\textendash}
\setlist[promptitemize,3]{label=\textperiodcentered}
\newlist{promptenumerate}{enumerate}{2}
\setlist[promptenumerate]{label=\arabic*., leftmargin=1.5em, itemsep=0.3pt, topsep=0.5pt, parsep=0pt, partopsep=0pt}
\newcommand{\promptcode}[1]{\par\addvspace{2pt}\noindent
  \colorbox{promptcodebg}{\parbox{\dimexpr\linewidth-2\fboxsep\relax}{%
    \fontfamily{txtt}\selectfont\footnotesize\frenchspacing #1}}\par\addvspace{3pt}}
\newenvironment{promptrow}{\begin{minipage}[t]{\linewidth}%
  \setlength{\parindent}{0pt}\setlength{\parskip}{2pt}}{\ifhmode\unskip\strut\fi\end{minipage}}
\newcommand{\promptgap}[1]{\noalign{\vskip #1}}
\newcommand{\prompttitle}[1]{\multicolumn{1}{@{}c@{}}{\fontsize{10}{12}\selectfont\bfseries
  \frenchspacing\rule[-5pt]{0pt}{15.8pt}#1}}
\makeatletter
\newenvironment{promptbox}[2]{%
  \par\begingroup
  \fontencoding{T1}\fontsize{9}{10.6}\selectfont
  \hyphenpenalty=10000 \exhyphenpenalty=10000 \emergencystretch=2em
  \setlength{\LTpre}{6pt}\setlength{\LTpost}{0pt}%
  \setlength{\LTcapwidth}{\linewidth}%
  \renewcommand{\arraystretch}{1}%
  \gdef\prompt@caption{#2}%
  \ifx\prompt@caption\@empty
    \gdef\prompt@close{\noalign{\vskip 4pt\hrule height 0.8pt\addtocounter{table}{-1}}}%
  \else
    \gdef\prompt@close{\noalign{\vskip 4pt\hrule height 0.8pt\nobreak}\caption{\prompt@caption}\\}%
  \fi
  \begin{longtable}{@{}p{\linewidth}@{}}
    \noalign{\hrule height 0.8pt}\prompttitle{#1}\\
    \noalign{\hrule height 0.4pt\vskip 4.5pt\hrule height 0pt}\endfirsthead
    \noalign{\hrule height 0.8pt}\prompttitle{#1 (continued)}\\
    \noalign{\hrule height 0.4pt\vskip 4.5pt\hrule height 0pt}\endhead
    \noalign{\vskip 4pt}\noalign{\hrule height 0.8pt}\endfoot
    \endlastfoot
}{%
  \prompt@close\end{longtable}%
  \endgroup\par\addvspace{6pt}}
\makeatother

\definecolor{cvprblue}{rgb}{0.21,0.49,0.74}
\usepackage[pagebackref,breaklinks,colorlinks,allcolors=cvprblue]{hyperref}

\def\confName{CVPR}
\def\confYear{2027}

\title{COMICA: A System for Collaborative Multimodal Iteration \\ in Computer-Aided Design}

\author{Tao Wu$^1$ \quad Yan Li$^1$ \quad William P McCarthy$^2$ \quad Guangyu Zhao$^3$ \quad Runhao Li$^1$ \quad Yewen Pu$^1$\\
$^1$Nanyang Technological University \quad $^2$ Autodesk \quad $^3$ Peking University \\
{\small \tt \{tao011@e., yan.l@, runhao001@e., yewen.pu@\}ntu.edu.sg} \\
{\small\ttfamily william.mccarthy@autodesk.com, zhaogy24@stu.pku.edu.cn}
}

\begin{document}
\twocolumn[{%
\renewcommand\twocolumn[1][]{#1}%
\maketitle

\vspace*{-15pt}
\begin{center}
  \centering
  \captionsetup{type=figure}
  \includegraphics[width=0.9\textwidth]{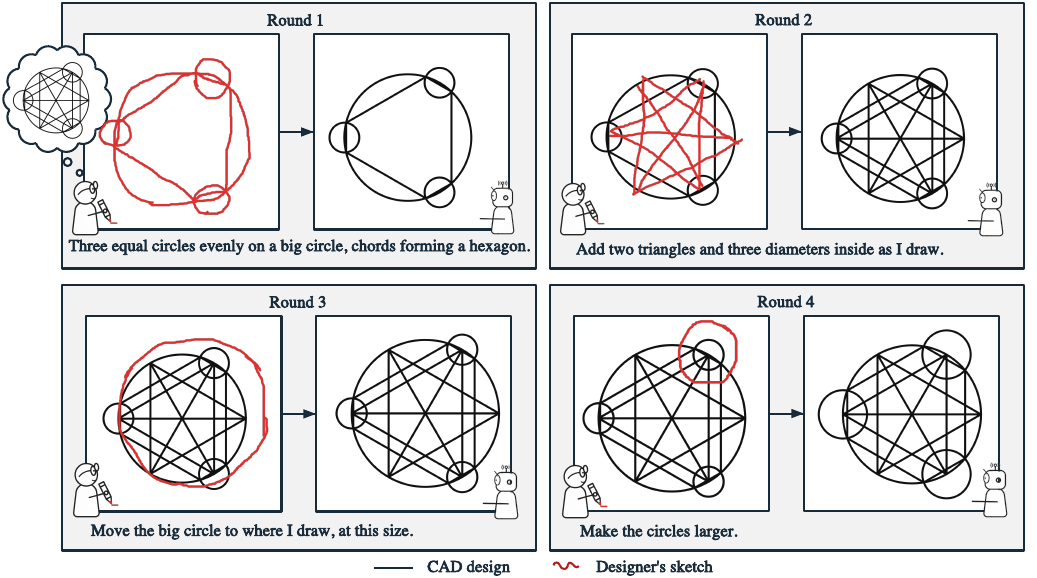}
  \captionof{figure}{A trajectory of a human designer iteratively creating a 2D CAD design with COMICA.
  In Round 3, the human indicates that the big circle needs to be adjusted, COMICA enlarges and repositions the circle while preserving the geometric relationships established in earlier rounds --- the small circles stay equally sized and evenly spaced around the big circle, and the lines and the circles remain connected.
  Naively applying a VLM to the editing request often breaks these implicitly assumed relationships.
  }
  \label{fig:teaser}
\end{center}%
}]
\begin{abstract}
We study the problem of collaborative design creation on 2D computer-aided design (CAD).
A human designer starts with a target design in mind.
The designer then communicates to an AI agent over multiple iteration rounds on how to edit the design, using both freehand drawings and text, until it matches the target design.
Analyzing 2,415 rounds of human-human collaborative design iteration from an existing corpus, mrCAD, reveals that humans often (88.2\% of the time) only explicitly communicate how to change part of the design, while implicitly assuming that the changes will not break existing geometric relationships between parts.
Building on this observation, we develop COMICA, a collaborative agent for 2D CAD capable of grounding multi-modal (drawing and text) edits while maintaining consistent geometric relationships across iterations.
COMICA represents a design in two parts: a hierarchical tree consisting of low-level primitives (e.g., circles, arcs, lines) and high-level structures (e.g., repetitions, mirroring), and a constraint set over the nodes of the tree (e.g., alignment, concentricity).
In each round, COMICA grounds the editing instruction by first using a VLM to generate a set of patches that alter the tree and the constraint set, then runs a differential constraint solver to align the geometries of the updated tree to match the constraints.
In two user studies (n=80), COMICA reduced the time humans spent per successful design creation by about 20\% against a baseline that uses a VLM to directly edit the design.
In an offline evaluation, COMICA reduces rounds with structural, constraint, or unintended-edit failures from 31.7\% to 19.3\% with \mbox{GPT-6} Astra and from 23.7\% to 12.2\% with Claude Opus 5.5.
\end{abstract}

\section{Introduction}
\label{sec:intro}
Design creation is an iterative process, where a designer starts with an initial draft, and edits it over multiple rounds until they are satisfied ~\cite{schon1983reflective,suwa1997architects}.
Yet, manually editing design is a tedious process, involving creating and adjusting low-level geometries such as lines and curves --- for example, making a flowchart manually in PowerPoint.
This paper asks the question: What does it take to build a collaborative agent, where the designers can specify design changes naturally, and the agent grounds these instructions as reliable design edits over multiple iterations?

Most of the recent advancements on AI-assisted design creation, such as vector graphics~\cite{rodriguez2025starvector}, 3D scenes~\cite{yang2024holodeck}, and CAD models~\cite{mallis2025cad}, have focused on \emph{generation}, where the designer gives an image or text as input, and the agent generates a final design in 1-shot.
In this work, we study the collaborative, multi-modal \emph{iteration} (CoMI) setting introduced by mrCAD~\cite{mccarthy2025mrcad}.
In this setting, the designer specifies a design edit with a multi-modal instruction, containing both freehand drawing --- useful in conveying shape, position, and connectivity, and text --- useful in conveying specific sizes, constraints, and relationships ~\cite{goldschmidt1991dialectics}.
mrCAD established a large-scale human-human design creation corpus in the CoMI format, where a human designer instructed another human designer, acting as the AI assistant, to create 2D CAD designs over multiple turns.
mrCAD also finds that VLMs at the time (GPT-4O) cannot interpret multi-modal instructions, and would often make the current design drift further from the intended target, making it effectively unusable as a collaborative partner for CoMI tasks.

However, with the rapid advancement of VLMs' abilities in diagram and spatial understanding, today's VLMs often \emph{can} interpret multi-modal instructions, like those given in the mrCAD corpus (For some examples, see \cref{fig:gallery}).
Yet, we find that having VLMs directly editing the design often results in one of three failures: 1) inferring the wrong structural abstraction for a design part, 2) modifying parts of the design that ought to be kept the same, or 3) violating a geometric constraint between design parts (\cref{tab:unsaid}).
To find out why that is, we performed additional labeling of instructions in the human-human collaboration data from mrCAD to understand \emph{how} human designers naturally give design edit instructions to a fellow human.
Our most salient findings are: 1) most (88.2\%) instructions refer to cohesive subpart of the design rather than individual curves, and 2) many (38.7\%) instructions results in modifications in parts of the design that was not explicitly mentioned.
This behavior follows the principle of pragmatics ~\cite{grice1975logic, clark1986referring, clark1991grounding}, where the speaker in a conversation leaves part of the meaning unspoken, and it is up to the listener to infer these additional meanings from shared contexts.

We therefore argue that, in order to collaborate effectively with a human, a CoMI agent must maintain the structural consistency that the human implicitly assumes throughout design iteration.
To realize this, we propose COMICA, a training-free framework for CoMI agents.
It maintains a consistent design state across iterations, consisting of a \textbf{hierarchical tree} --- containing layers of primitives, objects, and structures, and a \textbf{constraint set} --- a set of geometric predicates such as coincident and parallelism over the tree nodes.
To ground an editing instruction, COMICA does the following.
First, an off-the-shelf VLM grounds the instruction as a patch to both the tree and the constraint set.
The VLM makes the decision on what tree structure to modify, and what set of constraint to update or to remove, based on the user's instruction.
Second, the patch is applied to obtain an updated tree and an updated constraint set.
Lastly, it runs constraint optimization on the floating point parameters (such as coordinates of the control points of the geometries) in the tree in order to satisfy the constraint.
The constraint optimization is performed via compiling the tree and constraint into Pytorch, and using auto-differentiation.
It is fast enough for a user to drag control points on the design canvas and have the design change shapes in real time.

\begin{table*}[t]
\centering\small
\renewcommand{\tabularxcolumn}[1]{m{#1}}
\renewcommand{\arraystretch}{1.15}
\setlength{\tabcolsep}{5pt}
\begin{tabularx}{\textwidth}{@{}llcc>{\raggedright\arraybackslash}X@{}}
\toprule
& Agent error & \makecell{GPT-6\\Astra} & \makecell{Claude\\Opus 5.5} & Why direct editing fails \\
\midrule
\multirow{2}{*}{Structure}
& Structural abstraction  & 44.9 & 26.4 & Humans name objects (72.1\%); the agent sees only curves. \\
& Collateral modification & 14.6 & 13.3 & Humans address only part (88.2\%); the agent alters the rest. \\
\midrule
Relationships
& Constraint violation    & 10.3 & 8.9  & Humans keep connections (89.0\%); the agent breaks them. \\
\bottomrule
\end{tabularx}
\caption{Errors of VLM agents that edit coordinates directly (Sec.~4.2), grouped by what humans leave unsaid.
Agent error rates (\%) are the fraction of rounds with at least one such error, over generation rounds for structural abstraction and over refinement rounds for the other two.
Human statistics (in parentheses) are from 2,415 rounds of human--human collaboration in mrCAD (Sec.~2.1) and are counted per instruction, per round, or per connection, so they are not directly comparable to the agent's per-round error rates.}
\label{tab:unsaid}
\end{table*}

In two real-time user studies with 80 participants (end-users recruited on prolific), human-COMICA teams were able to successfully create challenging CAD designs with 20\% fewer time compared to human-GPT6 teams. COMICA also resulted in lower reported workload, and satisfied more of the target's geometric relationships.
On an offline evaluation of the mrCAD corpus, COMICA reduced the rounds needing correction from 31.7\% to 19.3\% using \mbox{GPT-6} Astra as the base VLM, and from 23.7\% to 12.2\% using Claude Opus 5.5~\cite{anthropic2026opus55}.
To show generalization, we augment COMICA to be able to generate simple flowcharts with rectangular boxes and arrows, along with text and image uploads (\cref{sec:exp_beyond}). We then use this augmented system to generate this paper's \cref{fig:teaser}.

Our main contributions are:
\begin{itemize}
    \item An in-depth analysis of the mrCAD corpus identifying the key challenge for CoMI as implicit structural preservation over iteration rounds.
    \item COMICA, a training-free framework that collaborates with humans in the CoMI task by maintaining a persistent design state across iteration rounds.
    \item Evaluation of the COMICA system against both real human participants and offline evaluations over the mrCAD corpus, establishing its efficacy.
\end{itemize}

\section{Collaborative Multimodal Iteration}
\label{sec:comi}

\begin{figure}[t]
  \centering
  \includegraphics[width=\linewidth]{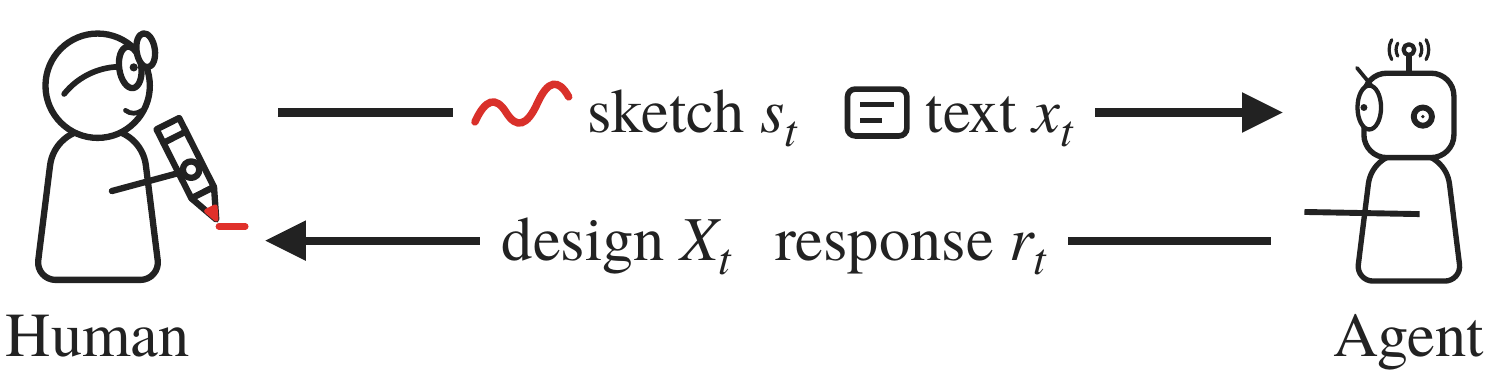}
  \caption{\textbf{Formulation of CoMI.}
In round $t$, the human sends a multi-modal instruction consisting of drawing $s_t$ and text $x_t$, and the agent returns the updated geometry $X_t$ and an optional response $r_t$; $X_t$ becomes the starting point of the next round.
}
  \label{fig:comi_task}
\end{figure}

We recap the CoMI task format, as described by ~\cite{mccarthy2025mrcad}.
An overview is given in ~\cref{fig:comi_task}.
A CoMI task of $T$ rounds produces a sequence of designs $\{X_t\}_{t=0}^{T}$, where $X_t$ is the geometry after round $t$ and $X_0$ is empty or an existing design to be revised.
In 2D CAD, $X_t$ is a set of primitives (lines, arcs, and circles) with their parameters.
The human has in mind a target $G=(X^\star,\Psi^\star)$, where $\Psi^\star$ is the set of relationships the final design must satisfy, including relations between primitives (\eg, tangency, equal size) and dimensions (\eg, a given radius). We treat $G$ as fixed so that progress towards it can be measured.

In round $t$, working toward $G$, the human decides what the design should become, denoted $\tilde{X}_t$, and sends a message $m_t=(s_t,x_t)$: a sketch $s_t$ drawn on the current canvas, text $x_t$, or both.
The agent $\mathcal{A}$ updates the geometry (\cref{fig:comi_task}),
\begin{equation}
(X_t,\ r_t)=\mathcal{A}(X_{t-1},\ m_t),
\label{eq:agent}
\end{equation}
We denote by $\Psi_t$ the relations the human expects to hold after round $t$.

\subsection{Additional Annotations over mrCAD corpus}
\label{sec:comi_annotation}

We analyze 2,415 rounds from 1,000 mrCAD training trials (disjoint from the
evaluation trials in \cref{sec:exp}), labeled by two expert annotators
(91\% agreement; details in the supplementary material).
In mrCAD, a \emph{designer} sees the target and instructs a \emph{maker},
who edits the design.
In 88.2\% of rounds, the instruction addresses only part of the design,
leaving two things unsaid.
First, \emph{structure}: 72.1\% of instructions refer to objects or
structures rather than curves, as in ``bring the circles in this ring closer
together.''
Second, \emph{relationships}: makers keep 89.0\% of existing connections even
on edited parts, and adjust unmentioned connected parts in 38.7\% of
refinement rounds.
An agent that edits coordinates directly misses both (\cref{tab:unsaid}):
seeing only curves, it loses structure and alters parts the human left
unchanged; keeping no record of relationships, it breaks them.

\begin{figure*}[t]
  \centering
  \includegraphics[width=\textwidth]{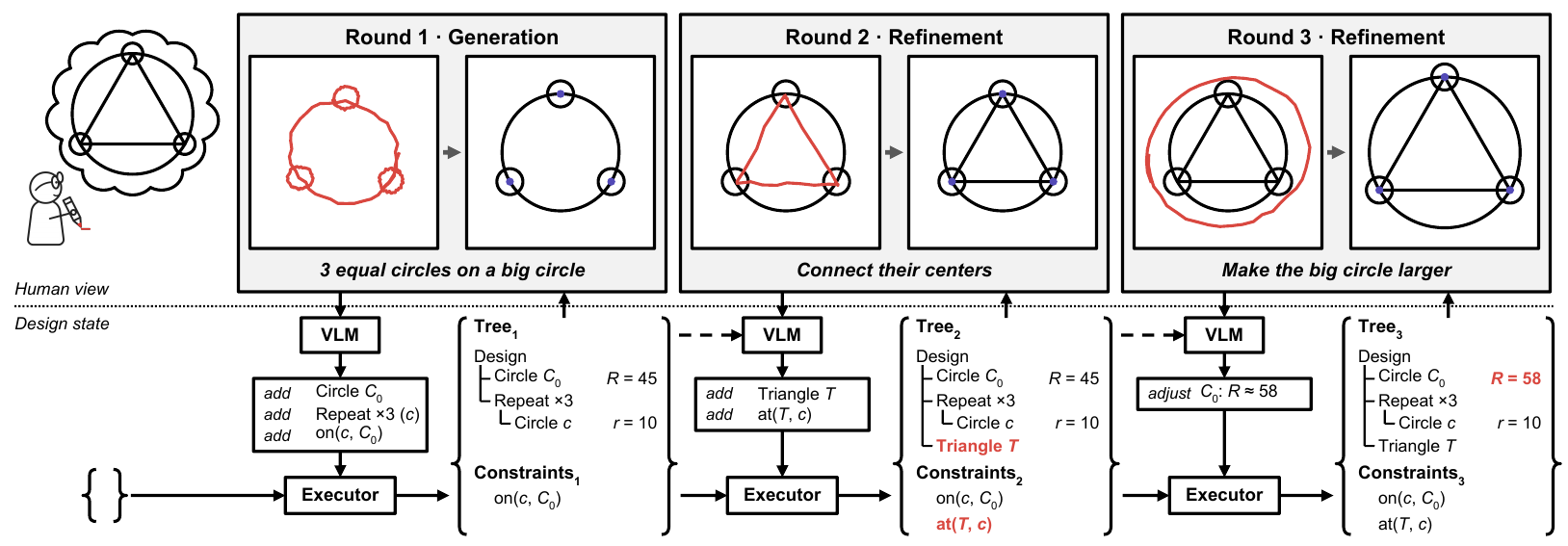}
\caption{\textbf{COMICA keeps a design state across rounds.}
\emph{Top:} only the human knows the target; each round, the human sends a sketch (red), text, or both.
\emph{Bottom:} the design state (tree and constraints) is passed across rounds; the VLM writes only each round's edit, and the Executor computes exact geometry.
Blue dots mark $\mathrm{on}(c,C_0)$, kept in every round.
Round~1: the sketch gives positions and the text gives ``equal,'' so three rough circles become one circle repeated three times.
Round~3: the human only asks to enlarge the big circle; with the constraints kept, the small circles move outward and the triangle stretches, whereas direct coordinate editing would leave them behind.}
  \label{fig:pipeline}
\end{figure*}

\section{Method}
\label{sec:method}
In CoMI, each instruction is brief and relies on what earlier rounds established (\cref{sec:comi_annotation}).
COMICA therefore maintains a consistent design representation throughout the iteration: a hierarchical tree $\tau$ and a constraint set $\Phi$ in a CAD DSL (\cref{sec:method_dsl}).
In each round, an off-the-shelf VLM grounds the instruction as a patch to both the tree and the constraints $(\Delta_\tau, \Delta_\Phi)$ (\cref{sec:method_grounding}).
The patch is then applied to update both the tree and the constraint set.
Finally, a constraint optimization is performed to make the parameters --- all floating-point values in the tree --- consistent with the updated constraint set (\cref{fig:pipeline}).

\subsection{Representing Design and Design Edits}
\label{sec:method_dsl}

\paragraph{Representing a Design}
The design at round $t$ consists of a tree $\tau_t$ and a constraint set $\Phi_t$, with $\tau_0$ and $\Phi_0$ empty.

\textbf{Hierarchical Tree.}
The tree $\tau$ organizes the design at the levels at which humans describe changes: primitives (lines, arcs, circles), objects (\eg, rectangles, polygons), and structures (\eg, repetitions, mirrors, compositions).
Structures ensure geometric regularities by construction.
For example, in \cref{fig:pipeline} Round 1, the word ``equal'' turns three rough circles into a structure with one circle $c$ repeated three times, with a single radius $r$.
We let $\theta$ be all the floating-point parameters of the tree $\tau$, consisting of all the coordinates and structural parameters such as rotation angles.

\textbf{Constraint Set.}
Relationships between nodes are recorded in a set $\Phi$.
Each $\phi\in\Phi$ is a predicate (coincidence, tangency, equality, or a dimension value) over nodes of the hierarchical tree, with a cost $E_\phi(\theta)\ge0$.
When the cost is 0, the constraint holds.
In \cref{fig:pipeline}, $\mathrm{on}(c,C_0)$ keeps the small circles on the big circle $C_0$.

\paragraph{Editing a Design}
Editing a design consists of two steps: applying a patch and optimizing the parameters.

\textbf{Applying a Patch.}
A tree patch $\Delta_\tau$ adds, removes, or replaces nodes of the tree.
The parameter values in $\Delta_\tau$ only serve as targets $\tilde\theta$; their final values are determined by the constraint optimization below.
A constraint patch $\Delta_\Phi=(N,R)$ consists of new constraints $N$ and released constraints $R$.
The constraint set is then updated as
\begin{equation}
\Phi_t=\big(\Phi_{t-1}\setminus(R^{\checkmark}\cup\Phi_{t-1}^{-})\big)\cup N,
\label{eq:update}
\end{equation}
where $R^{\checkmark}\subseteq R$ are the released constraints that cite evidence in the current instruction (\cref{sec:method_grounding}), and $\Phi_{t-1}^{-}$ are the constraints on the nodes removed by $\Delta_\tau$.
For example, in Round~2 of \cref{fig:pipeline}, $\Delta_\tau$ adds the triangle $T$, and $N=\{\mathrm{at}(T,c)\}$ places its vertices at the circle centers.

\textbf{Constraint Optimization.}
After the patch is applied, the parameters $\theta$ are optimized to be consistent with the updated constraint set $\Phi_t$:
\begin{equation}
\theta_t=\operatorname*{lexmin}_{\theta:\ E_\phi(\theta)=0\ \forall\phi\in\Phi_t}\big(\|\theta_{P}-\tilde{\theta}_{P}\|,\ \|\theta-\theta_{t-1}\|\big),
\label{eq:solve}
\end{equation}
where $P$ are the nodes with targets, and $\operatorname{lexmin}$ first matches the targets as closely as possible and then minimizes the change from the previous design.

\subsection{Grounding Human Instruction as Design Edits}
\label{sec:method_grounding}
In round $t$, the human gives an instruction $m_t=(s_t,x_t)$, consisting of a text $x_t$ and a sketch $s_t$.
COMICA processes the instruction as follows:
\begin{equation}
\begin{aligned}
(\Delta_\tau,\Delta_\Phi)&=\mathrm{VLM}(\tau_{t-1},\Phi_{t-1},x_t,I_t),\\
(\tau_t,\Phi_t)&=\mathrm{Exec}(\tau_{t-1},\Phi_{t-1},\Delta_\tau,\Delta_\Phi).
\end{aligned}
\label{eq:comica}
\end{equation}
The input image $I_t=\mathrm{Render}(\tau_{t-1})\oplus s_t$ draws the sketch in red over the current design in black (\cref{fig:pipeline}).
The VLM outputs a tree patch and a constraint patch, and $\mathrm{Exec}$ applies them and then performs the constraint optimization (\cref{sec:method_dsl}).

\textbf{Tree Patch.}
In the first round, the VLM writes the whole tree, starting from the empty $\tau_0$.
In later rounds, it writes only the nodes it adds, removes, or changes, so that the rest of the tree is kept as it is.
The VLM is prompted to change only the node that the instruction refers to.
For example, in Round~3 of \cref{fig:pipeline}, ``make the big circle larger'' refers to $C_0$, so only its radius changes.

\textbf{Constraint Patch.}
Every new constraint in $N$ and every released constraint in $R$ cites its evidence: a phrase quoted from $x_t$, or the sketch $s_t$.
New constraints come from two sources.
From the sketch, the VLM infers connections (\eg, coincidence and tangency) between new nodes or between new and existing nodes.
The text supplies the numbers the human states and the relationships the human requests.
Values estimated from the sketch only serve as targets $\tilde\theta$.
For example, in Round~3 of \cref{fig:pipeline}, the radius $R\approx58$ estimated from the sketch becomes a target rather than a constraint $R=58$.
Relationships that merely happen to hold are not recorded, since a rough sketch cannot tell intended relationships from accidental ones.

\textbf{Guarantees.}
The design satisfies three guarantees after every round $t$.
First, every constraint holds, including the numbers the human states: $E_\phi(\theta_t)\le10^{-6}$ for all $\phi\in\Phi_t$, since an edit is rejected if no solution satisfies every constraint.
Second, no constraint is lost without evidence: $\Phi_{t-1}\setminus\Phi_t\subseteq R^{\checkmark}\cup\Phi_{t-1}^{-}$, by \cref{eq:update} and the evidence check.
Third, nodes not connected to the nodes with targets stay where they were: $\theta_{t,p}=\theta_{t-1,p}$ for every such node $p$, by the second term of \cref{eq:solve}.
These guarantees concern only how an edit is executed, not whether the VLM interprets the instruction correctly.

\begin{figure*}[p]
  \centering
  \captionsetup{skip=3pt}
  \includegraphics[width=0.95\textwidth]{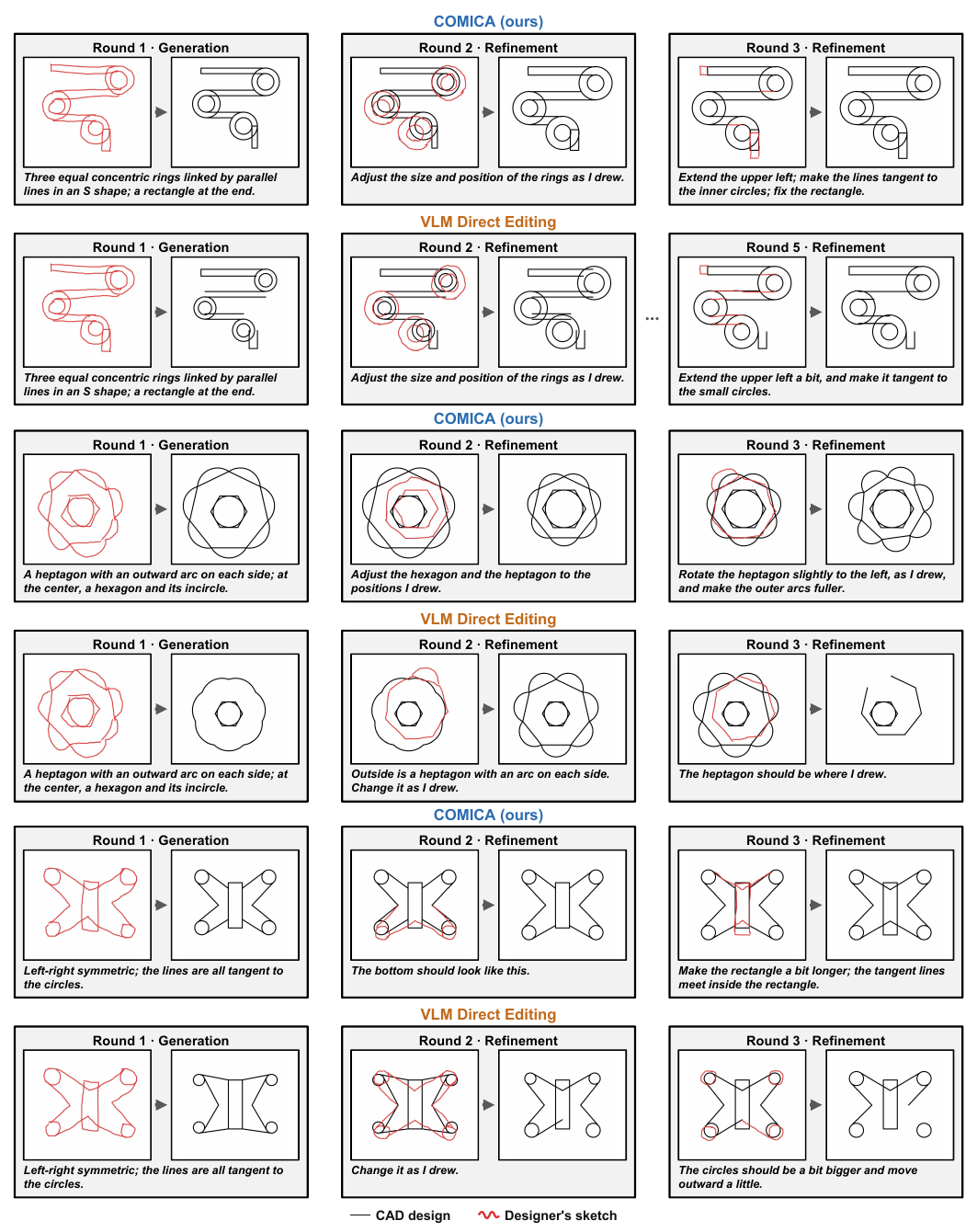}
\caption{\textbf{Multi-round comparison of COMICA and VLM direct editing.}
Each pair of rows starts from the same target and first-round input, using COMICA (blue) or direct editing (orange) with the same VLM; ``\dots'' marks omitted rounds.
A good result matches the target in shape and keeps established relationships (\eg, tangency).
Direct editing often breaks them: in Example~1, the lines never attach to the rings, and the human still asks for tangency in Round~5; in Examples~2 and~3, edits break existing structure.}
  \label{fig:gallery}
\end{figure*}

\section{Experiments}
\label{sec:exp}
We evaluate whether maintaining implicit structure and constraints reduces the human's effort, asking four questions:
(1) Does COMICA reduce human time and effort in real-time collaboration (\cref{sec:exp_user})?
(2) Given the same design and message, does it make the requested edit while keeping what the human leaves unsaid (\cref{sec:exp_offline})?
(3) Do the tree and the constraints each contribute (\cref{sec:exp_ablation})?
(4) Does the framework extend beyond CAD (\cref{sec:exp_beyond})?

\subsection{User Studies}
\label{sec:exp_user}
We run two user studies to test whether maintaining geometric constraints reduces the human effort needed to guide an agent to a target design, and whether it improves design quality.
Study~1 examines interaction through text and sketches; Study~2 additionally allows dragging shapes, to assess the role of maintained constraints under direct manipulation. Each study recruits 40 Prolific participants and compares COMICA with direct editing on the same 40 mrCAD targets~\cite{mccarthy2025mrcad}.
The participant sees a target that the agent does not, and guides the agent until satisfied with the design or until 600 seconds of human time have elapsed (agent time excluded).
Each participant completes four tasks on distinct targets, two per system, in counterbalanced order.
Both systems run on Claude Opus 5.5 and are presented under neutral names.
The studies were approved by our institution's IRB, and all participants gave informed consent; further details are in the supplementary material.

\begin{figure}[t]
  \centering
  \includegraphics[width=\linewidth]{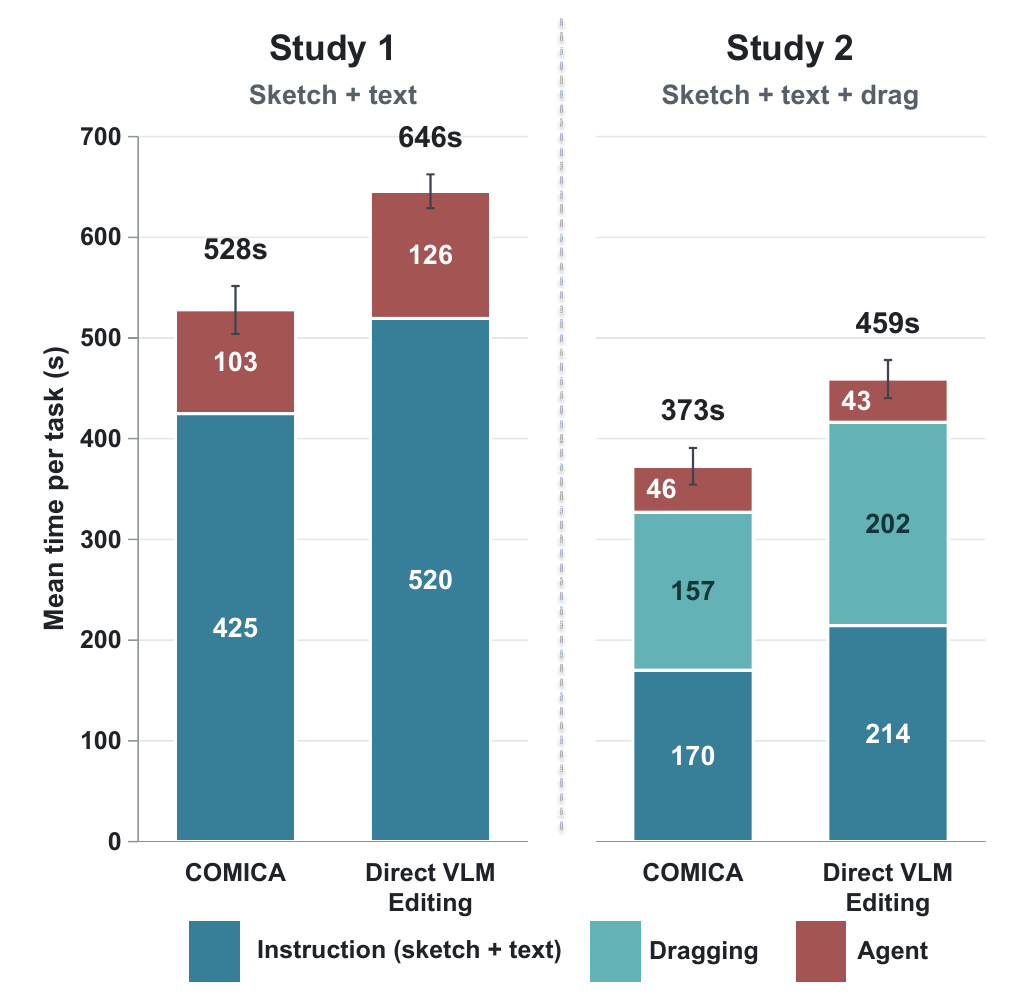}
  \caption{\textbf{Where the time goes in the user studies (mean per task).}
  Each bar splits the time into instructing (sketch and text), dragging (Study~2 only), and agent time; the human's time is the first two.
  Error bars: $\pm1$ s.e.m. of the total.
  With COMICA, humans spend about 20\% less time in both studies, while agent time is similar; in Study~2, they also drag less, as dragging moves connected parts with it.}
  \label{fig:time_breakdown}
\end{figure}

\paragraph{Metrics}
We measure human cost and design quality.
Human cost includes the human's time, the numbers of instructions, undos, and drags, and the NASA-TLX workload~\cite{hart1988development}.
Design quality has two parts, since a close shape does not imply correct relations: shape is measured by $1-$Chamfer distance, and relations by constraint satisfaction, the fraction of the target's geometric relations that hold in the current design.
Further details on the metrics are in the supplementary material.

\begin{figure}[t]
  \centering
  \includegraphics[width=\linewidth]{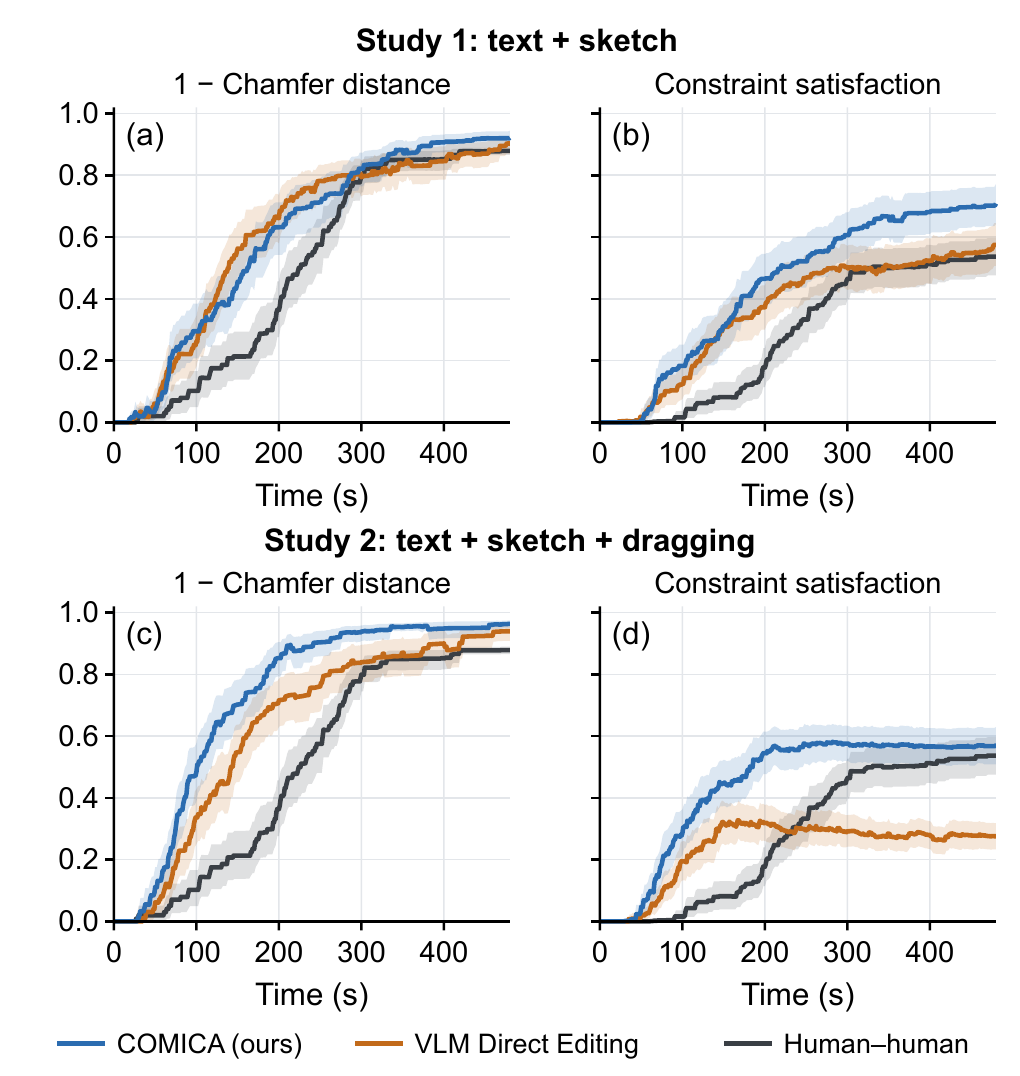}
\caption{\textbf{Design quality over time in the two user studies.}
Study~1 allows text and sketches, and Study~2 also allows dragging; both methods use the same VLM.
(a, c) show shape similarity, and (b, d) show constraint satisfaction, the fraction of the target's geometric relations that hold; the earlier a curve rises, the less time the human needs to approach the target.
With COMICA, the design approaches the target faster and keeps more relations; in Study~2, direct editing's constraint satisfaction declines after about two minutes, as dragging breaks connected relations.}
\label{fig:user_study_quality}
\end{figure}

\paragraph{Analysis}
COMICA lowers human cost in both studies while agent time stays similar (\cref{tab:user_study}).
Given the same time, COMICA brings the design closer to the target, most clearly in relations (\cref{fig:user_study_quality}b, d) and, in Study~2, also in shape (\cref{fig:user_study_quality}c): direct editing keeps only coordinates, so later edits break established relations that the human must restate, whereas COMICA keeps them as constraints.
Constraint satisfaction is lower for both systems in Study~2, as parts dragged by hand rarely land exactly where the target's relations hold.
The gap also widens there: dragging with direct editing moves only the dragged object and breaks its connections, so its constraint satisfaction declines after about two minutes.
Human--human collaboration approaches the target more slowly, as the human designer in mrCAD must place every curve by hand.
\Cref{fig:gallery} shows typical sessions.

\subsection{Offline Evaluation}
\label{sec:exp_offline}
We evaluate per-round editing reliability on the first 1,000 trials of mrCAD's evaluation split, disjoint from the training trials analyzed in \cref{sec:comi_annotation}.
For each round, we take the design before that round and the human's sketch and text in that round from the original mrCAD data, and have each method produce the result of that round.

\paragraph{Baselines}
All methods use the same base model and the same start design and message (details in the supplementary material).
Direct editing has the VLM modify coordinates directly~\cite{mccarthy2025mrcad,rodriguez2025starvector}; +Self-correction lets it revise once after viewing the rendered result; +Relationship hints gives it, as text, the relationships COMICA holds in each round; Code editing has it edit a program of the design.
\begin{table}[t]
  \centering
  \small
  \setlength{\tabcolsep}{4pt}
  \begin{tabular*}{\linewidth}{@{\extracolsep{\fill}}l cc cc@{}}
    \toprule
    & \multicolumn{2}{c}{Study 1} & \multicolumn{2}{c}{Study 2} \\
    \cmidrule(lr){2-3} \cmidrule(lr){4-5}
    & COMICA & Direct & COMICA & Direct \\
    \midrule
    Human time (s) $\downarrow$        & \textbf{425} & 520 & \textbf{327} & 416 \\
    Agent time (s)                      & 103  & 126  & 46   & 43   \\
    Instructions $\downarrow$           & \textbf{6.2}  & 8.2  & 2.6  & 2.8  \\
    Undos $\downarrow$                  & \textbf{0.5}  & 1.2  & 1.6  & 1.9  \\
    Drags $\downarrow$                  & --   & --   & \textbf{25.6} & 35.6 \\
    NASA-TLX $\downarrow$               & \textbf{54.1}  & 64.7 & \textbf{43.8} & 56.4 \\
    \bottomrule
  \end{tabular*}
\caption{\textbf{Human cost in the user studies (mean per task).}
Study~2 also allows dragging. NASA-TLX measures perceived workload; bold: significant ($p<0.05$).
With COMICA, humans spend about 20\% less time and report lower workload.}
  \label{tab:user_study}
\end{table}

\begin{table}[t]
  \centering
  \footnotesize
  \setlength{\tabcolsep}{0.8pt}
  \begin{tabular*}{\linewidth}{@{\extracolsep{\fill}}ll c cc c@{}}
    \toprule
    \makecell[l]{Base\\model} & Method
      & \makecell{Structural\\Abstraction} & \makecell{Collateral\\Modification} & \makecell{Constraint\\Violation}
      & \makecell{Overall\\Failure} \\
    \midrule
    \multirow{5}{*}{\makecell[l]{GPT-6\\Astra}}
      & Direct editing        & 44.9 & 14.6 & 10.3 & 31.7 \\
      & \ +Self-correction    & 43.6 & 10.2 & 7.4  & 28.2 \\
      & \ +Relationship hints & 44.9$^\dagger$ & 13.2 & 7.4 & 29.7 \\
      & Code editing          & 41.2 & 11.5 & 10.3 & 29.7 \\
      & \textbf{COMICA}       & \textbf{26.9} & \textbf{8.3} & \textbf{4.6} & \textbf{19.3} \\
    \midrule
    \multirow{2}{*}{\makecell[l]{Claude\\Opus 5.5}}
      & Direct editing        & 26.4 & 13.3 & 8.9 & 23.7 \\
      & \textbf{COMICA}       & \textbf{12.3} & \textbf{6.3} & \textbf{4.2} & \textbf{12.2} \\
    \bottomrule
  \end{tabular*}
\caption{\textbf{Failure rates on mrCAD (\%, lower is better).}
All methods start from the same design and instruction. Structural abstraction is measured on generation rounds, the other two errors on refinement rounds, and overall failure on all rounds.
$^\dagger$Same as direct editing, as hints apply only in refinement.
Giving the VLM the relationships as text (+Relationship hints) helps little; they must be kept as constraints.}
  \label{tab:offline_results}
\end{table}

\paragraph{Metrics}
A round fails if the method returns no usable answer or makes one of three
errors, each judged against what the human designer did in the same round
rather than against COMICA's constraints.
On generation rounds, a VLM judge (Claude Opus 5.5, on blind renderings
without knowing which method produced them; $\kappa{=}0.91$ against human
labels) flags \emph{structural abstraction}, losing structure such as
repetition or symmetry.
On refinement rounds, geometric rules flag \emph{collateral modification},
changing or removing a curve that the human left unchanged, and
\emph{constraint violation}, breaking a connection of the start design that
the human kept.
The first two reflect unsaid structure and the third unsaid relationships
(\cref{sec:comi_annotation,tab:unsaid}).
These errors cover about three quarters of the failures we annotated, so
failure rates are lower bounds.

\paragraph{Analysis}
With both GPT-6 Astra and Claude Opus 5.5, COMICA reduces the failure rate, by 39\% and 49\% respectively (\cref{tab:offline_results}), and each targeted error type is significantly reduced.
Giving the VLM the same relationships as text barely helps (+Relationship hints), and editing a program of the design does not keep them either (Code editing): relationships must be enforced, not merely told
The gains are not a trade between error types: for each type, direct editing fails where COMICA succeeds about three times as often as the reverse.
Nor does COMICA avoid errors by doing less: it leaves 2.4\% of refinement rounds unchanged, versus 2.3\% for direct editing.
Self-correction barely reduces structural abstraction, as the model leaves its output unchanged in about 84\% of rounds after viewing its rendered result, rarely noticing its own errors.
We also evaluated the much smaller Qwen3.5-9B~\cite{qwen3.5}, which often fails to read the sketch or to write a valid structured edit; all methods then fail in most rounds, so the comparison reflects the base model rather than the framework (supplementary material).

\subsection{Ablation Study}
\label{sec:exp_ablation}
\begin{table}[t]
\centering
\small
\setlength{\tabcolsep}{5pt}
\begin{tabular}{@{}cc ccc@{}}
\toprule
\makecell[b]{Tree} & \makecell[b]{Constraint\\Preservation}
  & \makecell[b]{Structural\\Abstraction}
  & \makecell[b]{Collateral\\Modification}
  & \makecell[b]{Constraint\\Violation} \\
\midrule
           &            & 44.9                  & 14.6 & 10.3 \\
\checkmark &            & 26.9 &  8.5 & 11.9 \\
\checkmark & \checkmark & 26.9                       &  8.3 &  4.6 \\
\bottomrule
\end{tabular}
\caption{\textbf{Ablation study} (\%, lower is better; GPT-6 Astra).
The tree reduces structural abstraction (44.9 to 26.9) and collateral modification (14.6 to 8.5).
Constraint preservation only acts in refinement rounds, so it leaves structural abstraction unchanged, yet it more than halves constraint violations (11.9 to 4.6).}
\label{tab:ablation}
\end{table}

\Cref{tab:ablation} shows that the two parts of the design state address different errors.
The tree lowers structural abstraction and collateral modification, as it expresses regularities as structure nodes and lets each edit change only the affected nodes.
On its own, however, it raises constraint violation above direct editing: an edited part moves, but the parts attached to it do not follow.
Adding the constraint table more than halves constraint violation, well below direct editing, without raising collateral modification, so the parts that now follow are the ones the human also changed.
The two are thus complementary: the tree limits what an edit changes, and the constraints determine what else must follow from it.

\subsection{Beyond 2D CAD}
\label{sec:exp_beyond}
COMICA describes a general framework for editing designs over multiple iterations.
We built prototypes for flowcharts and figure layouts: boxes and arrows form the design tree, and alignment and connection serve as constraints.
We use this prototype system to generate the opening figure of this paper over 25 rounds of iteration.

\begin{figure}[t]
  \centering
  \includegraphics[width=\linewidth]{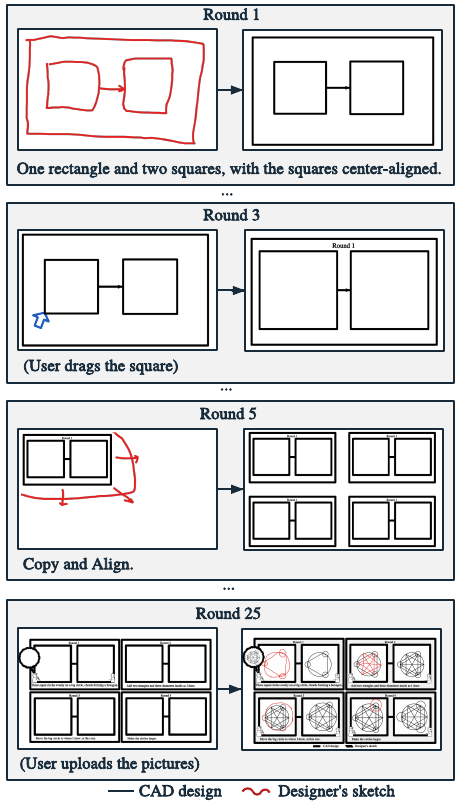}
\caption{\textbf{COMICA beyond 2D CAD: building a figure layout over 25 rounds.}
Boxes and arrows form the design tree, with alignment and connection as constraints; the human uses sketches (red), text, and dragging, and ``\dots'' marks omitted rounds.
Relations persist without being restated as the human drags (Round~3), copies (Round~5), and adds content (Round~25).
Only these parts and relations are new; the 2D CAD executor is reused as is.}
  \label{fig:beyond_cad}
\end{figure}

\section{Related Work}
\label{sec:related_work}

\paragraph{CAD editing through human interaction}
People convey CAD edits to a model~\cite{wu2021deepcad,khan2024text2cad,zhang2025flexcad} through text instructions~\cite{badagabettu2024query2cad,alrashedy2025generating,barkley2026cadsmith,yuan2025cad,sun2026llm4cad}, dialogue that adds reference images, screenshots, or selected geometry~\cite{yuan2026cad,zhou2026prompt2cad,zhou2025cadialogue}, or sketches parsed into CAD operations~\cite{seff2021vitruvion,li2020sketch2cad,li2022free2cad}.
These works focus on executing the current instruction correctly.
IterCAD~\cite{hu2026itercad} edits over multiple rounds, but the agent corrects itself against a CAD sandbox rather than working with a human.
Closest to ours, mrCAD~\cite{mccarthy2025mrcad} collects multi-round human--human refinement data in text and drawings, and finds VLMs markedly worse at refining designs than at generating them.
We instead study human--AI collaboration, where the human states only what is new; the agent must keep relations that still hold, leave unrelated parts untouched, and adjust connected parts when needed.

\vspace{-6pt}
\paragraph{Structured representation and geometric constraints}
CAD code and hierarchical programs record a design's structure~\cite{doris2026cad,rukhovich2025cad,jones2020shapeassembly,ellis2018learning}, but relations stay implicit in how coordinates are computed and are not maintained after an edit.
Constrained sketches~\cite{seff2020sketchgraphs,seff2021vitruvion,para2021sketchgen,ganin2021computer,dong2025histcad} and solver-based methods~\cite{pan2023logic,cheng2026vision2cad,gao2023pal,liu2023llm+,yang2024holodeck}, including AIDL~\cite{jones2025solver}, write relations as constraints for a solver, but fix them in a single generation.
COMICA instead decides each round which relations to keep or release, and an executor enforces them exactly, keeping designs consistent across edits.

\section{Conclusion}
We build a system, COMICA, capable of collaborating with a human in CoMI tasks.
COMICA works by keeping implicit geometric structures consistent by maintaining a persistent design state over multiple iteration rounds.
Offline evaluation with two VLMs and two user studies show that COMICA reduces
unintended changes and constraint violations and shortens the human's time.
We hope to extend this framework to other design domains in future work.

\section{LLM Usage Statement}
\label{sec:llm_usage}
{\setlength{\parfillskip}{0pt plus 0.15\linewidth}%
We used large language models (LLMs) in three ways.
(1) Method and experiments: COMICA uses GPT-6 Astra and Claude Opus 5.5 to interpret users' sketches and text instructions (Sec.~3); all baselines use the same models, and we additionally evaluate Qwen3.5-9B (Sec.~4); both systems in the user studies are built on Claude Opus 5.5, and COMICA drew figures in this main paper.
(2) Evaluation: in the offline evaluation, Claude Opus 5.5 serves as an automatic judge of error types in generation rounds, on blind renderings, and its judgments were validated against human labels (Sec.~4.2).
(3) Writing and coding: GPT-6 Astra and Claude Opus 5.5 were used to polish the language of the manuscript and to check it for consistency, and GPT-6 Astra assisted in writing experiment code.
The authors checked all content and take full responsibility.
\par}

\section*{Acknowledgments}
{\setlength{\parfillskip}{0pt plus 0.15\linewidth}%
Yewen Pu, Tao Wu, and Yan Li are supported by the NTU NAP Start Up Grant Award number \#025535-00001. We thank Saujas Vaduguru for helpful discussions throughout this project and for kind reviews of our manuscript.
\par}

{
    \small
    \bibliographystyle{ieeenat_fullname}
    \bibliography{main}
}

\clearpage
\appendix
\setcounter{page}{1}
\maketitlesupplementary

This supplementary material provides details that could not fit in the main
paper.
\Cref{sec:supp_annotation} presents our annotation analysis of the mrCAD
corpus, which supports the observations summarized in \cref{tab:unsaid}, and
introduces the three error types of direct VLM editing.
\Cref{sec:supp_dsl} defines the COMICA DSL, including all node types of the
design tree and the constraints it supports.
\Cref{sec:supp_solver} describes the implementation of the constraint
optimization.
\Cref{sec:supp_metrics} defines all evaluation metrics used in the main
paper and in this supplement, including the rules that detect each error
type.
\Cref{sec:supp_setup} gives the full setup of the two user studies and the
offline evaluation.
\Cref{sec:supp_results} reports additional experimental results and describes the four accompanying videos.
\Cref{sec:supp_prompts} lists all prompts used by COMICA.

\section{mrCAD Annotation Analysis}
\label{sec:supp_annotation}

This section details the analysis behind \cref{tab:unsaid}: how human makers
fill in what instructions leave unsaid (\cref{sec:supp_annotation_human}), and how direct
VLM editing fails exactly there (\cref{sec:supp_annotation_vlm}).

\subsection{Human Maker Behavior}
\label{sec:supp_annotation_human}

\paragraph{Data}
We randomly sample 1,000 trials (2,415 rounds) from the mrCAD training split,
disjoint from the evaluation trials in \cref{sec:exp}. Each trial
starts with a generation round, in which the designer describes the target
from scratch, followed by refinement rounds, in which the designer asks the
maker to fix the current design.

\paragraph{Annotation}
For each round, annotators see the target, the maker's design before and
after the round, and the designer's instruction (text and drawing), and answer
four questions:
\begin{itemize}[leftmargin=*,itemsep=1pt,topsep=2pt]
  \item \textbf{Scope}: does the instruction address the whole design or only
    part of it? Only part, in 88.2\% of rounds.
  \item \textbf{Reference level}: does it refer to objects or structures
    (\eg ``the ring of circles'') or to individual curves (\eg ``the left
    line'')? Structures, in 72.1\% of instructions. An instruction that mixes
    both is labeled as structure; a drawing-only instruction is judged from
    the drawing.
  \item \textbf{Kept connections}: of the connections attached to an edited
    part, how many does the maker keep? 89.0\% of connections. Two curves are
    \emph{connected} if they are linked by a geometric relationship, such as
    coincident points or tangency.
  \item \textbf{Unmentioned adjustment}: does the maker change a part that the
    instruction does not mention but that is connected to a mentioned part?
    Yes, in 38.7\% of refinement rounds.
\end{itemize}

\paragraph{Annotation procedure}
Two annotators independently labeled all 2,415 rounds, with an overall
agreement of 91\%.

\subsection{VLM Maker Behavior}
\label{sec:supp_annotation_vlm}

\begin{figure}[t]
\centering
\includegraphics[width=\linewidth]{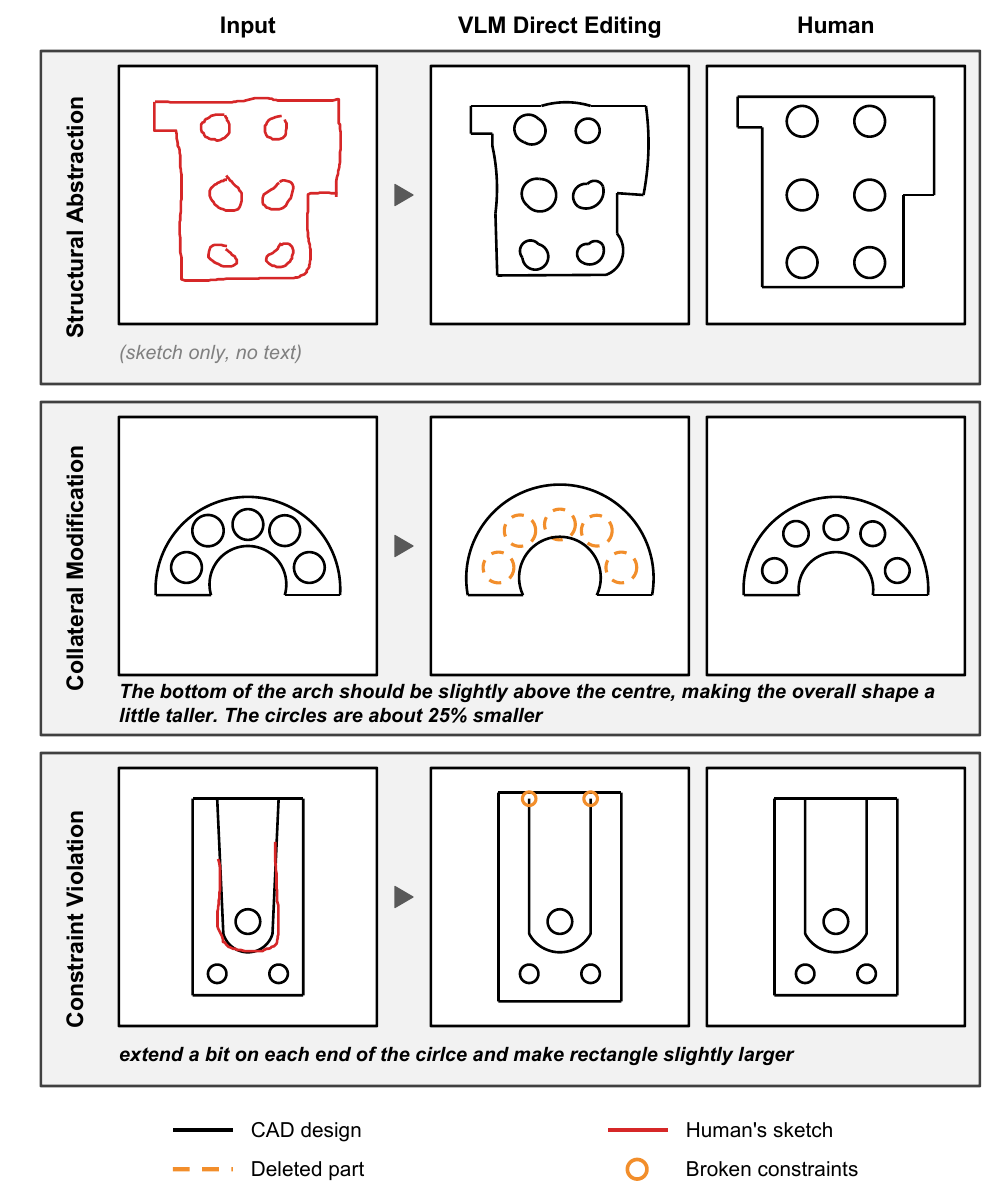}
\caption{Three failure modes of direct VLM editing on mrCAD rounds where the
human maker succeeds. From top to bottom: structural abstraction, collateral
modification, and constraint violation. Left: input (black: current design;
red: designer's sketch; text instruction below, verbatim). Middle: GPT-6
Astra editing curve coordinates directly. Right: the human maker's result.
Orange dashed curves: parts deleted by GPT-6 Astra; orange circles: broken
connections.}
\label{fig:supp_vlm_vs_human}
\end{figure}

\begin{figure*}[t]
  \centering
  \includegraphics[width=0.88\textwidth]{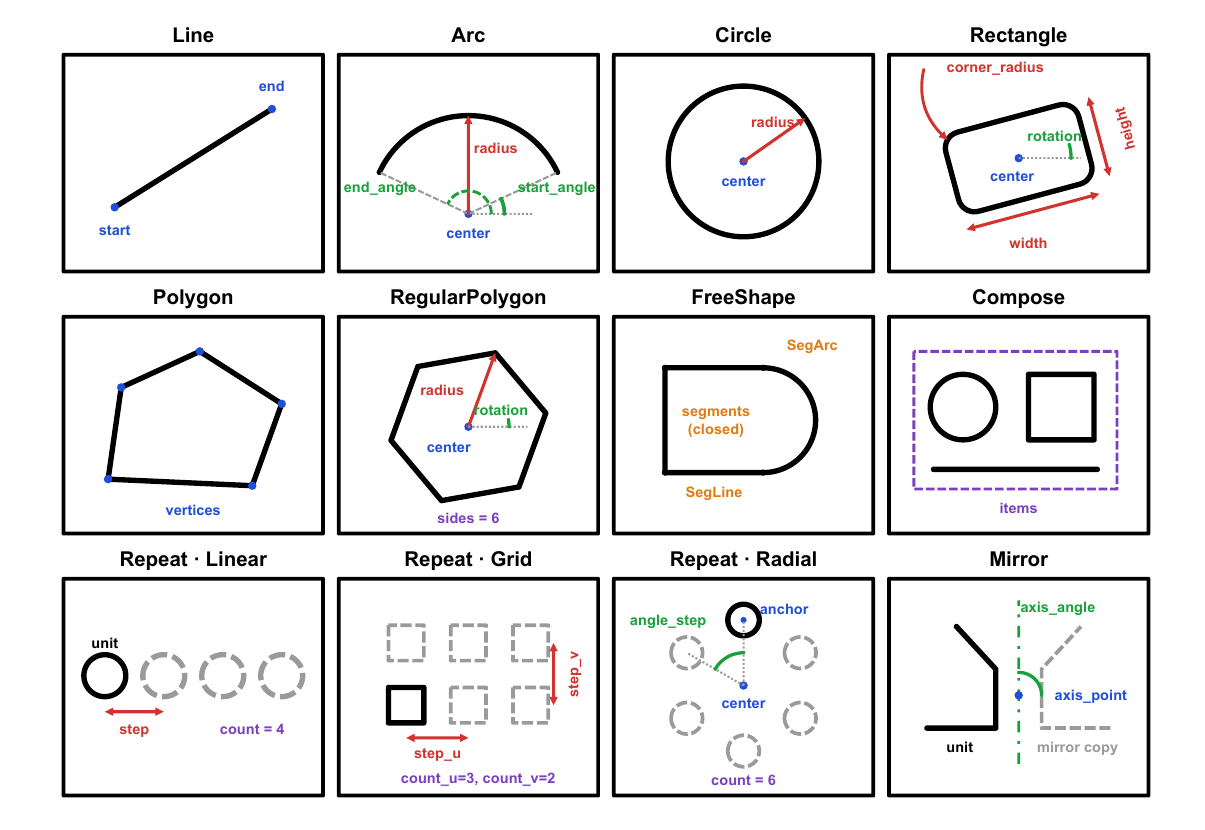}
  \caption{\textbf{Node types of the COMICA tree.}
  Primitives (Line, Arc, Circle), objects (Rectangle, Polygon,
  RegularPolygon, FreeShape), and structures (Compose, Repeat, Mirror), with
  their parameters: points in blue, lengths in red, angles in green, and
  counts and children in purple. Arcs are written by center, radius, and
  start and end angles; a FreeShape is a connected chain of line and arc
  segments. Dashed gray shapes are copies generated by a structure.}
  \label{fig:supp_dsl_nodes}
\end{figure*}

Following the maker evaluation of mrCAD, we let a VLM act as the maker on the
rounds of the offline evaluation (\cref{sec:exp}), which we call
\emph{direct VLM editing}: each round starts from the human maker's previous
design, and the VLM receives the same input as the human maker, cannot see
the target, and outputs the edited curve coordinates directly. Its errors fall
into three types, one for each thing the human maker fills in
(\cref{fig:supp_vlm_vs_human}):
\begin{itemize}[leftmargin=*,itemsep=1pt,topsep=2pt]
  \item \textbf{Structural abstraction}, mainly in generation rounds: the VLM
    traces the drawing curve by curve and loses the regularity it implies.
    In the first row, it copies the jitter of a stepped plate with six holes,
    while the human draws straight edges and six equal circles in two columns.
  \item \textbf{Collateral modification}: the VLM deletes or damages content
    that should be kept. In the second row, asked to make the arch taller and
    the circles smaller, it deletes all five circles.
  \item \textbf{Constraint violation}: connected curves come apart. In the
    third row, after the rectangle is enlarged, the vertical lines of the slot
    no longer meet its top edge.
\end{itemize}
Structural abstraction is judged by a VLM judge ($\kappa=0.91$ against human
labels on 155 rounds), and the other two types by geometric rules against the
human maker's result (\cref{sec:supp_metrics_offline}). \Cref{tab:unsaid} reports their
frequency, which equals the direct-editing rows of \cref{tab:offline_results}: all three
types occur with both GPT-6 Astra and Claude Opus 5.5, so they are not
specific to one model but a limitation of editing coordinates directly, where
structure and relationships are never represented explicitly.

These rates count a round once if it has at least one such error, and
together the three types cover about three quarters of the failures we
annotated, so they are lower bounds.

\section{COMICA DSL}
\label{sec:supp_dsl}

\begin{figure}[t]
  \centering
  \includegraphics[width=\linewidth]{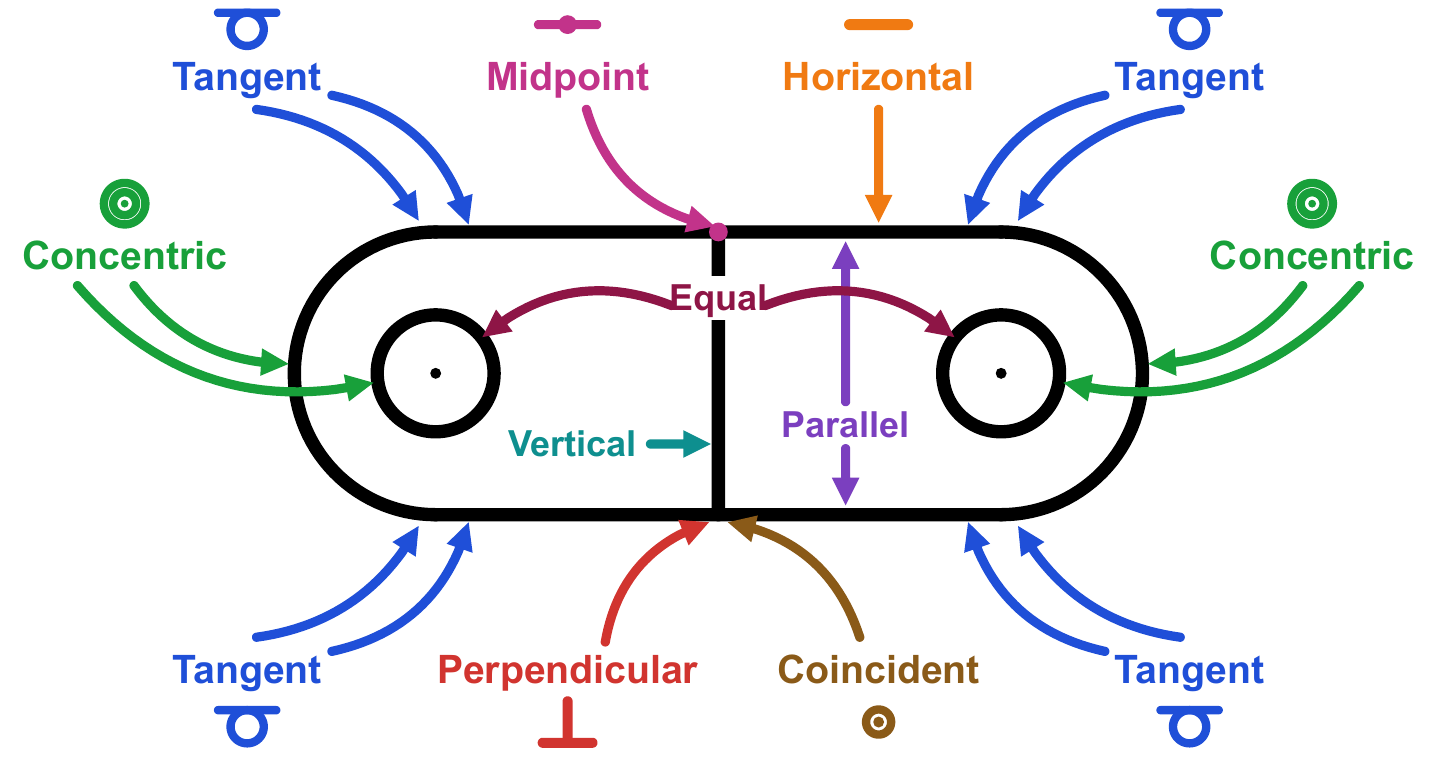}
  \caption{\textbf{Constraint types of COMICA}, illustrated on a slot with
  two holes. The VLM writes these nine relation types; numbers the human
  states, such as an angle or a distance, become dimensional constraints.
  Residuals of all types are given in \cref{tab:supp_constraint_residuals}.}
  \label{fig:supp_dsl_constraints}
\end{figure}

A COMICA design (main paper Sec.~3.1) consists of a hierarchical tree
(\cref{fig:supp_dsl_nodes}) and a constraint set (\cref{fig:supp_dsl_constraints}). The tree organizes a design
at the levels at which humans describe it. \emph{Primitives} are lines, arcs,
and circles. \emph{Objects} are rectangles, polygons, regular polygons, and
FreeShapes, which chain line and arc segments into an irregular contour.
\emph{Structures} group other nodes: a Compose holds independent components;
a Repeat copies its unit along a line, a grid, or around a center; and a
Mirror reflects its unit about an axis. Since a copy is determined by its
unit and the layout, all copies stay equal and regularly placed. The numeric fields of all nodes form the
parameters $\theta$ optimized in \cref{sec:supp_solver}. The constraint set
records the relations that must keep holding under edits (types in
\cref{tab:supp_constraint_residuals}). Constraints are either
\emph{connections}, which the VLM infers from the drawing where objects
should attach, or \emph{requirements}, which the human requests in text.
Every visible element has a name, so a constraint can refer to a point of a
specific copy, \eg \texttt{bolt@bolts:instance\_2.center}; a constraint
within one copy holds in every copy.

\section{Constraint Optimization Details}
\label{sec:supp_solver}

\paragraph{Constraint residuals}
The parameters $\theta$ are the numeric fields of the tree (control-point
coordinates, radii, angles, and layout steps); the tree topology is fixed
during optimization. Each constraint $\phi$ is a residual $E_\phi(\theta)$
whose rows are all zero exactly when $\phi$ holds
(\cref{tab:supp_constraint_residuals}). Rows requiring a point to lie on the
finite part of a segment or arc are inequalities; all others are equalities.
Discrete choices, such as the side of a tangency, are fixed before
optimization and never flipped. A number stated by the human is held exactly:
by fixing the field if it is a field of the tree (\eg a radius), and otherwise
as a dimensional constraint (\eg an angle or a distance).

\paragraph{Solving}
Eq.~(3) is solved in two stages. The first minimizes
$\lVert \theta_P - \tilde{\theta}_P \rVert^2$ subject to all constraints; the
second minimizes $\lVert \theta - \theta_{t-1} \rVert^2$ with the first-stage
objective bounded by its optimum, so the targets are never traded for a
smaller change. Each stage uses SQP (SciPy SLSQP) with exact Jacobians from
forward-mode automatic differentiation; redundant equality rows are removed
by pivoted QR. A few Newton steps on the constraints alone then project the
result onto the constraint set, and a candidate is accepted only if every
residual is within $10^{-6}$. Nodes not connected to the nodes with targets
are held fixed.

\paragraph{Dragging}
Dragging calls no VLM. Each frame solves the same problem with the dragged
point as the target: it starts from the previous frame and takes a few
prioritized Gauss--Newton steps, falling back to the full solve if any
constraint cannot be verified; the full solve also runs on release.
Replaying the recorded drags of Study~2, a frame takes 2.3\,ms
(median; 95th percentile 16.6\,ms).

\begin{table*}[t]
\centering
\small
\renewcommand{\arraystretch}{1.25}
\begin{tabularx}{\textwidth}{@{}l X@{}}
\toprule
Constraint $\phi$ & Residual $E_\phi(\theta)$ (the constraint holds when every row is $0$) \\
\midrule
Coincident (point--point) & $\mathbf{p}_a - \mathbf{p}_b$ \quad (difference of the $x$ and $y$ coordinates) \\
Coincident (point--curve) & $\hat{\mathbf{d}} \times (\mathbf{p} - \mathbf{q}_0)$ for a line, or $\lVert \mathbf{p} - \mathbf{c} \rVert - r$ for a circle/arc; plus one one-sided row keeping $\mathbf{p}$ within the finite segment or arc \\
Horizontal / Vertical & $y_1 - y_0$ \;/\; $x_1 - x_0$ \quad (of the two end points) \\
Parallel / Perpendicular & $\hat{\mathbf{d}}_a \times \hat{\mathbf{d}}_b$ \;/\; $\hat{\mathbf{d}}_a \cdot \hat{\mathbf{d}}_b$ \\
Tangent (line--circle) & $\operatorname{dist}_\pm(\mathbf{c}, \ell) - s\,r$, with side $s \in \{\pm 1\}$ fixed at the initial value; plus two one-sided rows keeping the contact point within the segment and within the arc \\
Tangent (circle--circle) & $\lVert \mathbf{c}_a - \mathbf{c}_b \rVert - (r_a + r_b)$ (external) or $\lVert \mathbf{c}_a - \mathbf{c}_b \rVert - \lvert r_a - r_b \rvert$ (internal); the branch is chosen once at the initial value \\
Midpoint & $\mathbf{p} - \tfrac{1}{2}(\mathbf{q}_0 + \mathbf{q}_1)$ \\
Concentric & $\mathbf{c}_a - \mathbf{c}_b$ \\
Equal & $\lVert \ell_a \rVert - \lVert \ell_b \rVert$ (lines) or $r_a - r_b$ (circles/arcs) \\
Angle & $\bigl(\hat{\mathbf{d}}_a \cdot \hat{\mathbf{d}}_b - \cos\alpha,\; \hat{\mathbf{d}}_a \times \hat{\mathbf{d}}_b - \sin\alpha\bigr)$, which handles the $0^\circ/360^\circ$ wrap-around \\
\begin{tabular}[t]{@{}l@{}}Distance / Length /\\ Radius / Diameter\end{tabular} &measured value $-$ specified value $v$, \ie $\lVert \mathbf{p}_a - \mathbf{p}_b \rVert - v$, \; $\lVert \ell \rVert - v$, \; $r - v$, \; $2r - v$ \\
Offset & $\bigl(\hat{\mathbf{d}}_a \times \hat{\mathbf{d}}_b,\; \lvert \operatorname{dist}_\pm(\mathbf{m}_b, \ell_a) \rvert - v\bigr)$ \quad (parallel at distance $v$) \\
\bottomrule
\end{tabularx}
\caption{Residual $E_\phi$ of each constraint type. $\mathbf{p}$: point; $\ell$: line with end points $\mathbf{q}_0, \mathbf{q}_1$, unit direction $\hat{\mathbf{d}}$ and midpoint $\mathbf{m}$; $\mathbf{c}, r$: center and radius; $\operatorname{dist}_\pm$: signed point--line distance; $\times$: 2D cross product $a_x b_y - a_y b_x$. Equality rows are solved as $E_\phi = 0$; one-sided rows (a point must lie on the finite part of a curve) are inequalities. A constraint is satisfied when all its rows are within $10^{-6}$.}
\label{tab:supp_constraint_residuals}
\end{table*}

\section{Evaluation Metrics}
\label{sec:supp_metrics}

This section defines all metrics reported in the main paper and in this
supplementary material. All metrics are computed only on the curves on the
canvas (lines, arcs, and circles). COMICA's tree is first compiled into
curves, and no metric reads its tree or constraint set, so the two systems
are compared on the same representation. All distances are in mrCAD world
units. The following subsections cover the design-quality metrics of the user
studies, the human-cost metrics, and the per-round failure metrics of the
offline evaluation.

\subsection{Design-Quality Metrics}
\label{sec:supp_metrics_quality}

\paragraph{1$-$Chamfer}
We use the design distance of mrCAD~\cite{mccarthy2025mrcad}. Let $S_X$ be
the set of points obtained by sampling 10 evenly spaced points on every curve
of a design $X$. The one-sided distance from $X$ to another design $Y$ is
\begin{equation}
  D(X \to Y) = \frac{1}{|S_X|} \sum_{p \in S_X} \bar{d}(p, Y),
\end{equation}
where $\bar{d}(p, Y) = \min\big(1,\; \min_{c \in Y}
\operatorname{dist}(p, c) / d_{\max}\big)$, $\operatorname{dist}(p, c)$ is
the distance from point $p$ to curve $c$, and $d_{\max} = 10$, a quarter of
the canvas width, caps the contribution of each point. The design distance
averages the two directions,
\begin{equation}
  D(X, X^\star) = \tfrac{1}{2}\big[D(X \to X^\star) + D(X^\star \to X)\big],
\end{equation}
and we report $1 - D(X, X^\star)$; an empty design scores 0.

\paragraph{Primitive score $P$}
For a target curve $i$ and a design curve $j$ of the same type, let
$e^{\mathrm{pos}}_{ij}$ be their symmetric Hausdorff distance and
$e^{\mathrm{len}}_{ij}$ their length difference (segment length,
circumference, or arc length). Each error is scored by
$f(e, \tau) = 1$ if $e \le \tau$ and $\tau / e$ otherwise, and the pair
scores
\begin{equation}
  s_{ij} = \min\big(f(e^{\mathrm{pos}}_{ij}, 2),\;
  f(e^{\mathrm{len}}_{ij}, \max(0.2\,\ell_i, 2))\big),
\end{equation}
where $\ell_i$ is the length of the target curve. A one-to-one assignment
$\mathcal{M}$ (Hungarian) maximizes the total score, and
\begin{equation}
  P = \frac{1}{\max(|X^\star|, |X|)} \sum_{(i,j) \in \mathcal{M}} s_{ij},
\end{equation}
where $|X|$ is the number of curves in $X$, so both missing and extra curves
lower $P$.

\paragraph{Constraint satisfaction rate (CSR)}
The target relations $\Psi^\star$ are detected on the exact target geometry
$X^\star$: coincident endpoints, an endpoint on a curve, midpoints,
horizontal and vertical lines, parallel lines, perpendicular lines that meet,
equal lengths and radii, concentricity, and tangency (line--circle and
circle--circle). Redundant relations are removed, \eg $n$ equal circles give
$n-1$ relations. A relation is checked on the design curves matched to its
target curves; a pair is used if it scores full credit in $P$ or is the
unique optimal partner of its target curve in $\mathcal{M}$, and a relation
with an unmatched curve does not hold. A relation holds if its residual is
within the detector's tolerance: $10^{-4}$ of the design size (the largest
distance between control points) for distances, and $0.1^\circ$ for
directions, so relations must hold essentially exactly. The constraint
satisfaction rate is
\begin{equation}
  \mathrm{CSR} = \frac{1}{|\Psi^\star|} \sum_{\psi \in \Psi^\star}
  \mathbf{1}\big[\psi \text{ holds in } X\big],
\end{equation}
and $\mathrm{CSR} = 1$ when $\Psi^\star = \emptyset$.

\paragraph{Reconstruction score}
The reconstruction score combines the two parts,
\begin{equation}
  S = \tfrac{1}{2}\,P + \tfrac{1}{2}\,\mathrm{CSR},
\end{equation}
and $S = P$ when $\Psi^\star = \emptyset$. $S$ is high only when the curve
types, positions, and relations are all correct, which complements
1$-$Chamfer, as the latter only measures how close the point sets are.
$S$ also determined the performance bonus in the user studies: the bonus
grows linearly from $S = 0.4$ (without dragging) or $0.5$ (with dragging)
and reaches its maximum at $S = 0.9$. $S$ was computed only after a task
was submitted.

\subsection{Human-Cost Metrics}
\label{sec:supp_metrics_cost}

Human time is the time participants spend issuing instructions and dragging,
excluding the agent's execution time. The numbers of instructions, undos, and
drags are taken from the interaction logs. Workload is measured by the Raw
NASA-TLX, the unweighted mean of the ratings on six dimensions
(\cref{sec:supp_results_tlx}).

\subsection{Offline Per-Round Failure Metrics}
\label{sec:supp_metrics_offline}

On generation rounds, structural abstraction (losing structure such as
repetition or symmetry) is judged by Claude Opus 5.5 on blind renderings,
with an agreement of $\kappa = 0.91$ against human labels. On refinement
rounds, errors are judged against the human maker's result in the same
round. \emph{Collateral modification}: a curve of the start design that the human kept unchanged is removed or changed in the output.
\emph{Constraint violation}: a connection of the start design (detected with a tolerance of 0.6) that the human kept is broken in the output. A coincident end or an end on a curve is
broken if it touches no curve within 0.6; a tangency or concentricity is
broken if its residual is at most $\max(r_0 + 0.25, 0.5)$ in the human's
result but above $\max(2r_0, 1)$ in the output, where $r_0$ is its residual
in the start design; a smooth joint is broken if its angle is at most
$10^\circ$ in the human's result but above $20^\circ$ in the output. Start
curves are matched to output curves by a one-to-one assignment (same type,
Hausdorff distance at most 15). A connection broken only because its curve
was removed counts as collateral modification only. A round fails if the
method returns no usable result or makes any of these errors. Methods are
compared with exact McNemar tests on paired rounds.

\clearpage
\section{Experiment Details}
\label{sec:supp_setup}

\subsection{User Study Setup}
\label{sec:supp_setup_user}

\paragraph{Study design}
We conducted two user studies comparing COMICA with the baseline, Direct VLM
Editing. The two studies differ only in the interaction modalities available
to users: in Study~1, users issue instructions through sketches and text only;
Study~2 additionally allows direct dragging, so that users can move and resize
shapes directly. Both studies follow a within-subject design, in which each
participant completes tasks with both systems, reducing the influence of
individual differences on the comparison. Both studies use the same 40 target
designs, and each target is completed twice with each system, giving 160 tasks
per study and 80 per system. Both systems are presented under neutral names.

\paragraph{Participant recruitment}
Participants were recruited through Prolific. They completed the entire study
in a web-based interface without installing any software, and submitted a
completion code on Prolific at the end. We used Prolific's exclusion feature
to ensure that no participant took part more than once. Participants received
a base payment of \pounds 14, plus a performance bonus based on the final
design quality of each task to encourage careful work.

\paragraph{Procedure}
Before the main tasks, participants completed an interactive tutorial that
introduced the interface page by page and required them to perform basic
operations, such as drawing and dragging, themselves; some pages included
short comprehension checks. Participants then watched a short demonstration
and completed a practice task, proceeding to the main tasks only after their
design reached a set quality standard, which ensured that all participants had mastered the basic
operations. Each participant then completed four
main tasks on four different targets, alternating between the two systems in
one of two orders: COMICA, Direct VLM Editing, COMICA, Direct VLM Editing, or
the reverse. Tasks were assigned so that each target was completed the same
number of times with each system. After each task, participants filled out the NASA-TLX questionnaire, rating
their workload on six dimensions: mental demand, physical demand, temporal
demand, performance, effort, and frustration.

\paragraph{Time limit and logging}
Each task had a limit of 600\,s of participant time. The timer paused while
the agent was executing, so the limit constrained only the participant's own
time and was unaffected by system response speed; a task ended automatically
at the limit. We separately logged the time spent issuing instructions, the
time spent dragging (Study~2 only), and the agent's execution time, as well as
the design after every round, for the time and quality analyses.

\subsection{Offline Evaluation Setup}
\label{sec:supp_setup_offline}

\paragraph{Per-round evaluation}
The offline evaluation uses the first 1,000 trials of the mrCAD evaluation
split, comprising 1,000 generation rounds and 1,466 refinement rounds. For
every round, the starting design and the instruction are taken from the
original mrCAD records, all methods receive identical inputs, and no method's
output from the previous round is carried over to the next.

\paragraph{COMICA's starting state}
In deployment, COMICA keeps its own state across rounds; in the offline
evaluation, however, every round starts from a human-drawn canvas that
contains only curves. We therefore build COMICA's state in three steps before
each refinement round. First, the curves are rewritten as a hierarchical tree
by deterministic rules; each node must compile back to its source curves
within $2\times10^{-3}$, and no relation is inferred in this step. Second,
one additional call to the same base model reads this tree and a rendering of
the current canvas, and writes the coincident, concentric, and tangent
connections the drawer intended; this call sees neither the target design,
nor the human maker's answer for that round, nor the designer's instruction.
Third, these connections are made exact with the least movement: each curve
may move by at most one grid diagonal ($\sqrt{2}$, as all mrCAD control
points lie on an integer grid), and connections that cannot be satisfied are
discarded. COMICA then edits this state following the designer's
instruction, using the same pipeline as in the user studies.

\paragraph{Baselines}
All methods use the same base model. Direct editing follows mrCAD's official
maker protocol and sees the trial's preceding dialogue history, whereas
COMICA sees only its current state and the instruction of the round;
+Self-correction shows the model its result after direct editing and allows
one correction. +Relationship hints receives, as text, the same connections
that COMICA holds at the start of the same round, but the model still outputs
coordinates itself; on the 1,190 refinement rounds with hints, its constraint
violation rate is 8.2\%, compared with 5.6\% for COMICA ($p=0.010$). Code
editing has the model rewrite the entire drawing program, with no tree patch,
constraints, or solver.

\paragraph{Failure criteria and ablation}
A round fails if the method returns no usable result or makes any of the
errors defined in \cref{sec:supp_metrics_offline}: structural abstraction on
generation rounds, and collateral modification or constraint violation on
refinement rounds. The overall failure rate is computed over all rounds, and
methods are compared with exact McNemar tests on the same rounds. In the
ablation (Tab.~4), the variant with the tree but without constraint
preservation replays COMICA's edit responses and removes only the
connections built for the starting state, so it differs from COMICA in
constraint preservation alone; the variant with neither is direct editing.

\begin{figure*}[t]
  \centering
  \includegraphics[width=\textwidth]{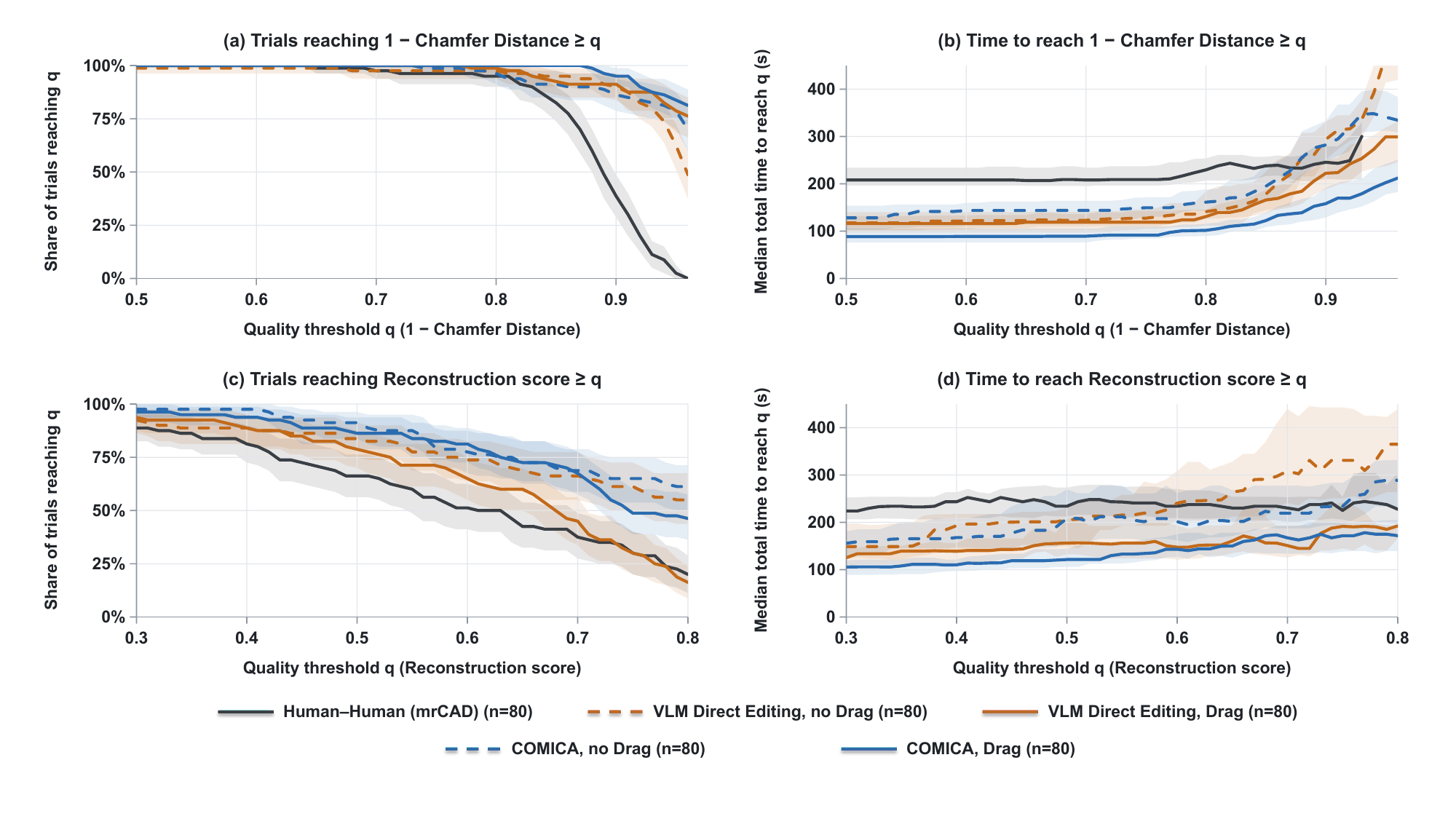}
  \caption{\textbf{Time-to-quality across quality thresholds.}
  For each threshold $q$, a trial reaches $q$ at the first moment (total designer\,+\,maker time) at which its design scores at least $q$.
  (a, c)~Share of trials that reach $q$.
  (b, d)~Median total time to reach $q$ among the trials that reach it, shown where at least 8 trials reach $q$.
  Top: 1$-$Chamfer; bottom: reconstruction score.
  Solid lines: with Drag; dashed lines: without Drag.
  Bands: bootstrap 95\% confidence intervals.
  Human--Human is a fixed random subset of 80 mrCAD trials, matching $n=80$ per system.
  Across thresholds, COMICA with Drag reaches $q$ in the largest share of trials and in the shortest time;
  \eg, at 1$-$Chamfer $\geq 0.8$ it needs a median of 102\,s, compared with 131\,s for Direct VLM Editing with Drag and 230\,s for Human--Human.
  At $q=0.9$, only 39\% of Human--Human trials reach the threshold, compared with 95\% for COMICA with Drag (median 158\,s).}
  \label{fig:supp_time_to_quality}
\end{figure*}

\section{More Experiment Results}
\label{sec:supp_results}

\subsection{Time-to-Quality Analysis}
\label{sec:supp_results_time_to_quality}

\Cref{fig:supp_time_to_quality} complements the quality-over-time curves of the
main paper by also counting trials that never reach a given quality within
the time limit. Across both metrics, COMICA reaches each threshold in more
trials and in less time, and the gap grows as the threshold becomes stricter:
at low thresholds the conditions differ mainly in speed, while at high
thresholds the others also succeed in far fewer trials. Time and success rate
must be read together, since the right column counts only the trials that
reach $q$; at high thresholds, Human--Human and Direct VLM Editing with Drag
look about as fast as COMICA, yet most of their trials never get there. For example, at 1$-$Chamfer $\geq 0.9$, 95\% of the COMICA trials with Drag
reach the threshold, compared with only 39\% of the Human--Human trials.

The two metrics also show where direct editing falls short. On 1$-$Chamfer,
which measures only shape, Direct VLM Editing stays competitive, and with
Drag it is nearly as fast as COMICA. On the reconstruction score, which also
requires the target's relations, its success rate drops sharply at high
thresholds, and even more with Drag: dragging helps it match the shape, but
each drag moves only the dragged object and breaks its connections. COMICA benefits more from Drag: without it, COMICA's lead on 1$-$Chamfer is small, but with it, COMICA is the fastest at almost
every threshold and keeps a high success rate on both metrics, as users fix
positions by dragging while its constraints keep the relations, with no need to restate them.

Human--Human dyads are slowest at low thresholds, \eg 230\,s to reach
1$-$Chamfer $\geq 0.8$ versus 102\,s for COMICA with Drag, and least likely
to reach high ones, as the human maker places every curve by hand. Their trials come
from mrCAD, with different participants, interface, and incentives, and
relations drawn by hand rarely hold as exactly as CSR requires, so this
comparison is indicative only. The curves use 80 of the 149 mrCAD trials on
the same 40 targets; across 30 further random subsets and all 149 trials,
the median time to reach 1$-$Chamfer $\geq 0.8$ ranges from 210\,s to
249\,s, and the ranking of the conditions is unchanged.

\clearpage
\begin{figure}[!t]
  \centering
  \includegraphics[width=\linewidth]{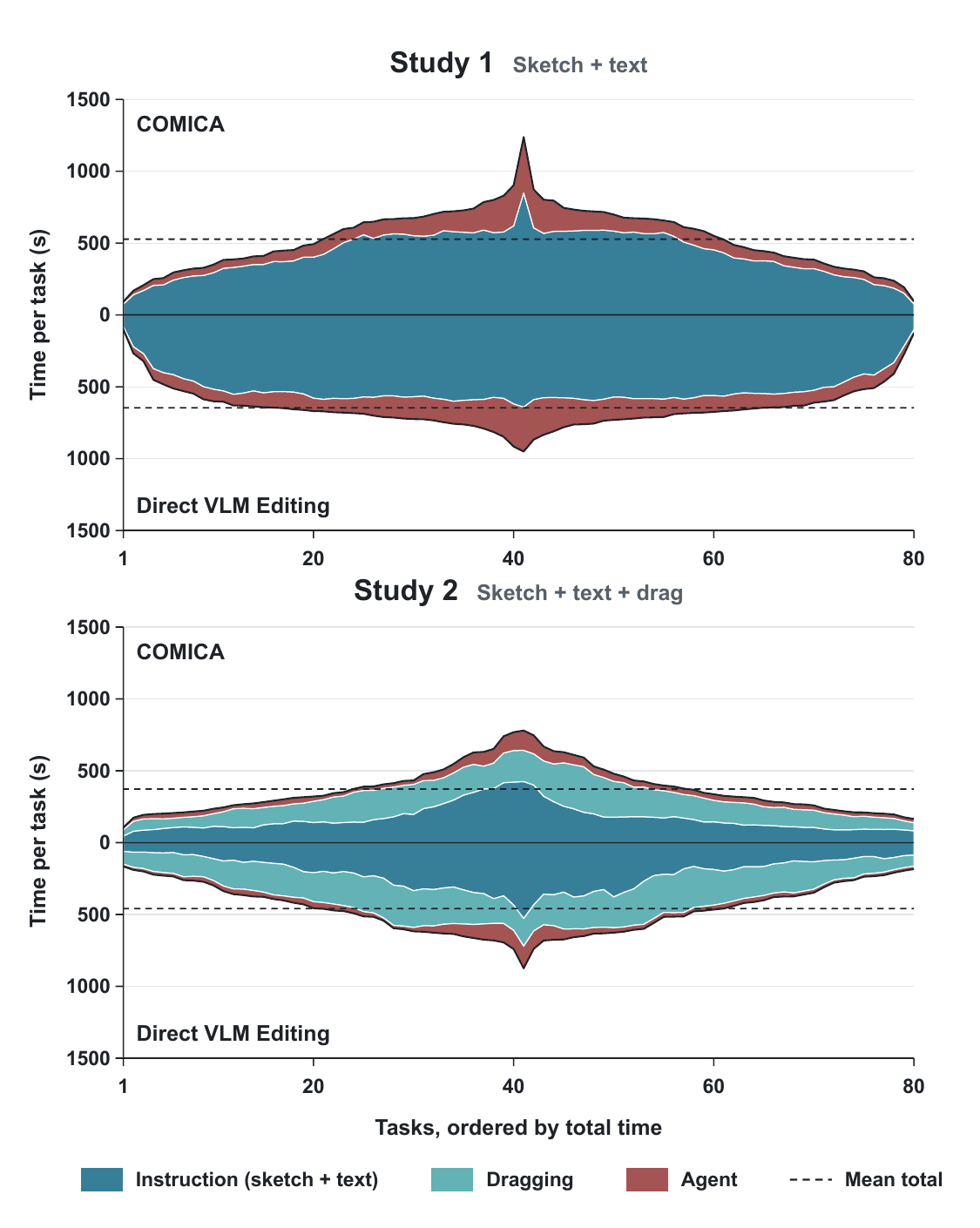}
  \caption{\textbf{Per-task time breakdown.}
  COMICA (above zero) and Direct VLM Editing (below) on 80 tasks each, ordered by total time with the longest in the middle (halves not paired).}
  \label{fig:supp_pertask_time}
\end{figure}

\subsection{Per-Task Time Breakdown}
\label{sec:supp_results_pertask_time}

In both studies, the COMICA ``mountain'' is clearly smaller than that of
Direct VLM Editing (\cref{fig:supp_pertask_time}): the mean total time per
task, including agent time, is 528\,s \vs 646\,s in Study~1 and 373\,s \vs
459\,s in Study~2, so COMICA saves about one fifth of the time with or
without dragging, and its time distribution is shorter overall, not only at
the peak. Agent execution takes a similar share for both systems, and most of
the gap lies on the user's side. In Study~1, users need 6.2 instructions per
task with COMICA, compared with 8.2 with Direct VLM Editing, as COMICA
interprets their intent more accurately. In Study~2, the numbers of
instructions are similar (2.6 \vs 2.8), but COMICA needs fewer drags
(25.6 \vs 35.6), as each of its edits lands closer to what the user intends
and less manual correction is required afterwards.

Adding dragging substantially reduces the time for both systems and leaves
fewer tasks unfinished, as users can correct positions and sizes directly
instead of describing them repeatedly in text. Since the two studies have
different participants, this reduction cannot be attributed to dragging
alone; notably, COMICA's lead is of similar size in both settings.

More tasks remain unfinished within the time limit with Direct VLM Editing
(30 \vs 20 in Study~1, 16 \vs 7 in Study~2). These tasks are recorded at the
600\,s limit, which is less than they would actually require, so the gap in
the figure is a conservative estimate. Restricting the comparison to
completed tasks, COMICA remains faster (median total time 438\,s \vs 639\,s
in Study~1 and 316\,s \vs 402\,s in Study~2). COMICA also reaches higher
design quality within the same time (Fig.~6 of the main paper), so its speed
does not come at the cost of quality, and including unfinished tasks through
quality thresholds leads to the same conclusion
(\cref{fig:supp_time_to_quality}).

\subsection{Subjective Workload (NASA-TLX)}
\label{sec:supp_results_tlx}

After each task, participants rated six dimensions on a 0--100 scale in steps
of 5: Mental Demand, Physical Demand, Temporal Demand, Performance, Effort,
and Frustration. For Performance, 0 denotes perfect success and 100 complete
failure, so lower is better on all six dimensions. We report the mean of each
dimension and the Raw TLX, the unweighted mean of the six ratings, over the
80 ratings per system in each study.

\begin{figure}[t]
  \centering
  \includegraphics[width=0.85\linewidth]{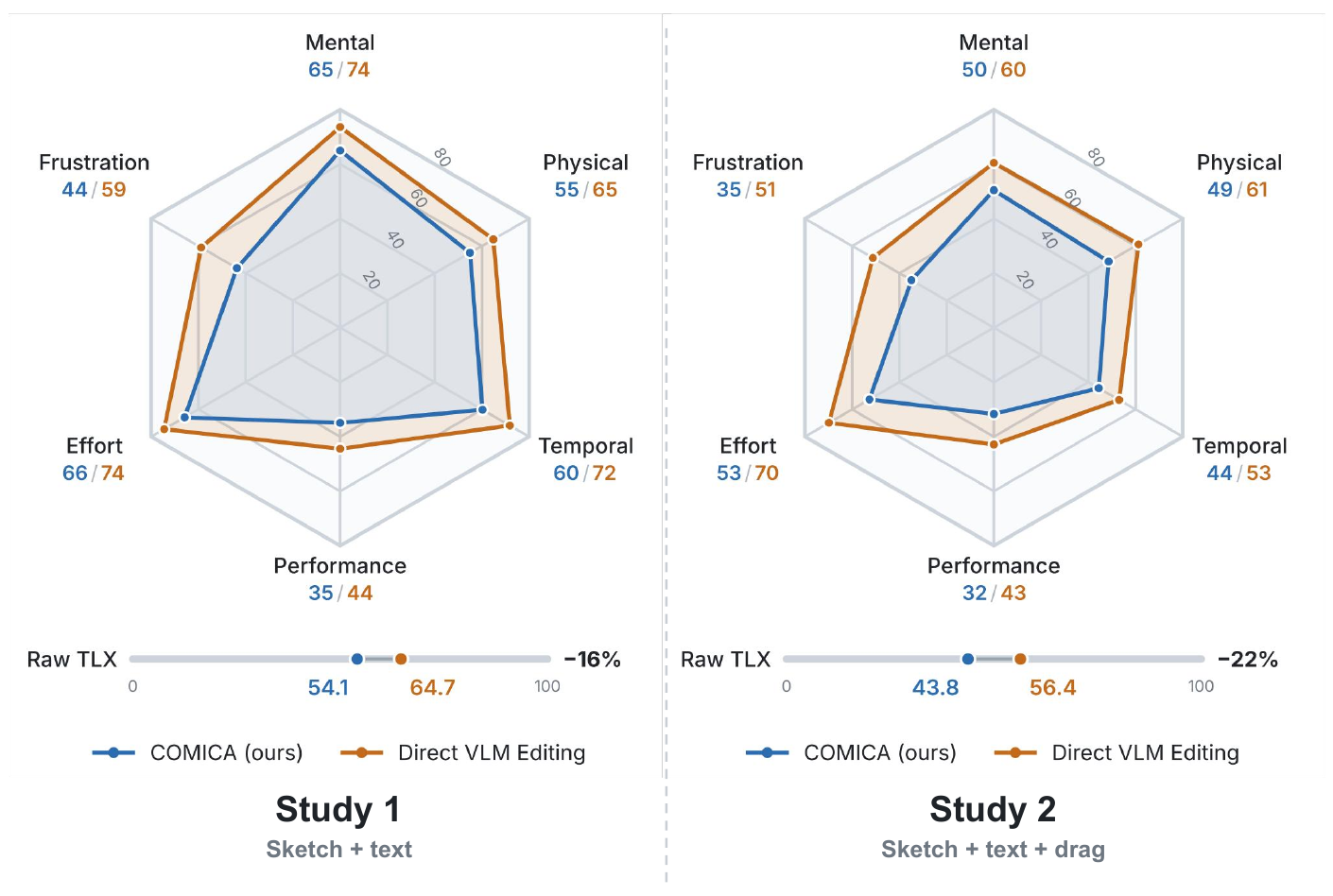}
  \caption{\textbf{NASA-TLX workload ratings in the two user studies} (0--100, lower is better).
  Values next to each axis give the mean scores for COMICA / Direct VLM Editing.
  The bar below each radar chart shows the overall Raw TLX (unweighted mean of the six dimensions)
  and the relative change.
  Left: Study~1 (sketch + text). Right: Study~2 (sketch + text + drag).
  Each condition has $n=80$ ratings per study.}
  \label{fig:supp_tlx}
\end{figure}

As shown in \cref{fig:supp_tlx}, COMICA yields lower mean workload than
Direct VLM Editing on all six dimensions in both studies. In Study~1
(sketch + text), Raw TLX drops from 64.7 to 54.1 ($-16\%$); in Study~2
(sketch + text + drag), it drops from 56.4 to 43.8 ($-22\%$), with the
largest reductions in Effort (69.8 $\rightarrow$ 52.7) and Frustration
(51.2 $\rightarrow$ 34.9). The consistent drop in Frustration across both
studies suggests that, with COMICA, users less often encounter results that
deviate from their intent and require repeated correction.

\clearpage
\subsection{Results with Qwen3.5-9B}
\label{sec:supp_results_qwen}

As noted in \cref{sec:exp_offline}, we also evaluated the much smaller Qwen3.5-9B~\cite{qwen3.5} as the base model.
This section describes the setup and uses qualitative examples to show where this model falls short.

\paragraph{Setup}
We use the same 1,000 mrCAD trials and the same per-round protocol as \cref{tab:offline_results}:
every round starts from the recorded canvas and instruction, without carrying outputs across rounds.
These trials come from mrCAD's held-out \texttt{eval\_verified\_complete} split and do not overlap
with the data used for fine-tuning below.
We compare three methods, all built on Qwen3.5-9B: direct editing; \emph{+Finetuned}, direct editing
with the model fine-tuned on mrCAD; and COMICA.

\paragraph{Fine-tuning}
We fine-tune the base model on mrCAD~\cite{mccarthy2025mrcad}.
The training set combines the \texttt{coverage\_verified} (2,294 games) and \texttt{coverage\_unverified}
(390 games) splits, and \texttt{eval\_verified\_incomplete} (303 games) is used for validation.
Each game becomes one multi-turn conversation that alternates between the designer's instruction, given as
the rendered current design ($256\times256$) together with the sketch or text, and the maker's edit, written as
a structured tool call. The loss is computed only on the maker's turns.
We apply LoRA (rank 32, $\alpha=16$, dropout 0.05) to the attention projections of both the vision encoder
and the language model, and train for 3 epochs (1,008 steps) with a learning rate of $10^{-4}$, 10 warmup steps,
and an effective batch size of 8, in bfloat16 on a single NVIDIA RTX PRO 6000 GPU (about 5 hours).
At inference time, the merged model is served with vLLM.

\begin{figure}[!t]
  \centering
  \includegraphics[width=\linewidth]{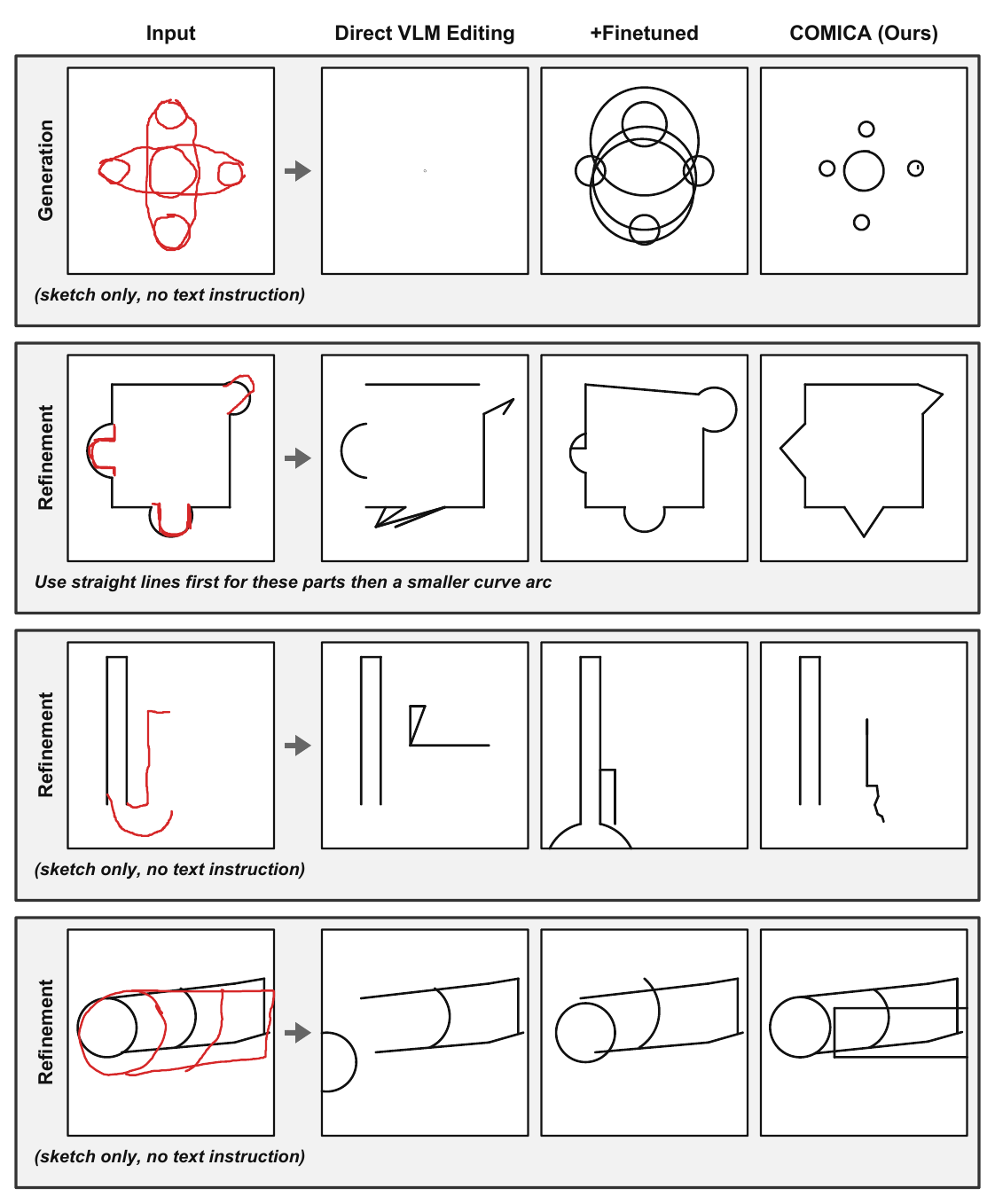}
  \caption{\textbf{Qualitative results with Qwen3.5-9B as the base model.}
  Each box shows one round from mrCAD.
  The first row is a generation round, which starts from an empty canvas;
  the other rows are refinement rounds, which start from the human maker's design of the previous round.
  \emph{Input} shows the designer's sketch (red) on top of the starting canvas (black),
  with the text instruction written below the box.
  The other columns show the designs produced by Direct VLM Editing, the fine-tuned direct-editing baseline (+Finetuned),
  and COMICA, all built on the same Qwen3.5-9B model and given the same input.}
  \label{fig:supp_qwen_qual}
\end{figure}

\paragraph{Qualitative analysis}
\Cref{fig:supp_qwen_qual} shows one generation round and three refinement rounds.
Across these examples, the main limitation of Qwen3.5-9B lies in understanding the sketch and the instruction,
which goes wrong before the framework comes into play.
In the generation round (first row), the designer sketches a cross made of five circles and the outline that
joins them. Direct editing draws almost nothing, and +Finetuned draws overlapping circles of the wrong size and
position. COMICA places the five circles in the sketched layout but omits the lines that join them,
so none of the methods recovers the full structure of the sketch.
The model also does not reliably follow the text instruction. In the second row, the instruction asks to draw
these parts with straight lines first and then add a smaller arc; direct editing breaks the existing outline apart,
COMICA draws the three tabs with straight lines but never adds the arcs, leaving pointed corners, and +Finetuned
keeps the round tabs without drawing them as instructed.
Freehand strokes are similarly hard for the model to turn into geometry. In the third row, the designer sketches a
hook, yet no method draws it: direct editing draws an unrelated shape, +Finetuned adds a misplaced half circle at
the bottom, and COMICA traces the stroke as a jagged polyline rather than abstracting it into lines and arcs.

The last row shows what the framework can and cannot do with such a model.
Both baselines move the circle and detach the ends of the lines from it, whereas COMICA's executor keeps these
connections. The model, however, misreads the sketch, and COMICA faithfully executes the resulting edit, adding an
extra rectangle. The 9B model also often fails to write a valid structured edit; such rounds produce no output and
are therefore not shown in the figure.
Overall, failures with Qwen3.5-9B come mainly from the base model's understanding of sketches and instructions
and from its structured output; COMICA's executor guarantees exact constraints and minimal change for the edits
it receives, but cannot make up for the model's misunderstandings, so this comparison reflects the base model
rather than the framework.

\subsection{Beyond 2D CAD}

\begin{figure}[H]
  \centering
  \includegraphics[height=0.85\textheight]{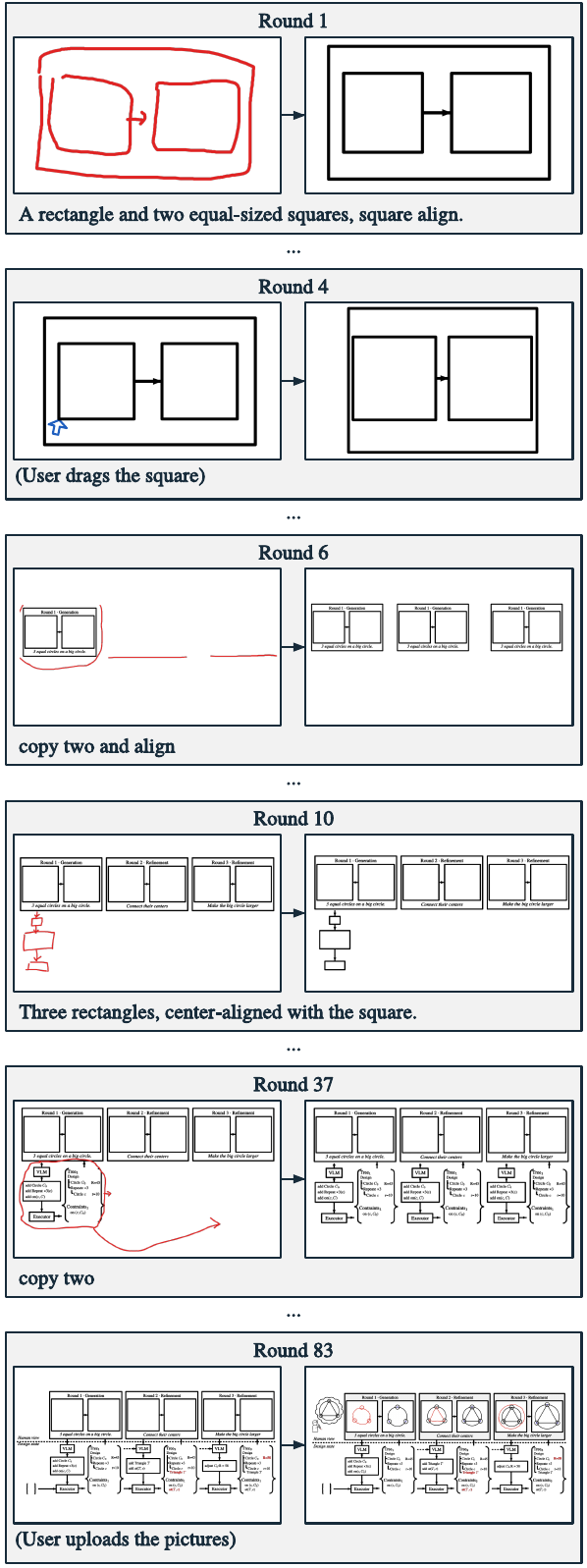}
  \caption{\textbf{COMICA beyond 2D CAD: building Fig.~3 of the main paper
  in 83 rounds} (selected rounds; instructions verbatim, sketches in red).
  Alignment and connections set up once are kept through dragging, copying,
  and adding content, so the human never has to restate them.}
  \label{fig:supp_build_pipeline}
\end{figure}

For a fun exercise, we ported
COMICA to diagram layout, which is another 2D design creation task with a broader audience.
The interaction loop and the constraint solver are
unchanged: the solver code is shared between the CAD and diagram versions,
and the original CAD tests pass on it. The port only adds diagram objects
(shapes with text, connectors, groups, and blocks that wrap the original
COMICA tree as is), layout constraints such as alignment and connection,
prompt sections appended to the original prompt, and rendering functions
such as connector routing and text layout.
In addition we also allow the user to upload and position their own images, and provides support to add texts.

We used this prototype, with GPT-6 Astra as the base model, to create \cref{fig:teaser}
and \cref{fig:pipeline} of the main paper, in 25 and 83 steps, respectively; \cref{fig:beyond_cad} of
the main paper shows the process for \cref{fig:teaser}, and \cref{fig:supp_build_pipeline}
shows the process for \cref{fig:pipeline}.
Compared to the uni-modal interaction of diagram creation (like that with Claude or GPT), this prototype allows for multi-modal adjustments and the ability to manually fine-tune small spacings, which provides a more intuitive experience.
Selected iteration steps of \cref{fig:teaser} and \cref{fig:pipeline} are given in \cref{fig:beyond_cad} and \cref{fig:supp_build_pipeline}, respectively.

\paragraph{Limitations}
There is not yet an mrCAD-like dataset for diagrams, with records of
multi-round human--human collaboration, target designs, and annotations, so
we cannot yet evaluate the diagram version quantitatively round by round as
in the CAD experiments.

\subsection{Supplementary Videos}
Four videos replay complete sessions on two targets: Example~1 uses the target of gallery example~4 (Fig.~18, top), and Example~2 is an additional target.
In \texttt{*\_TextDrawings.mp4} the user gives text and sketches (as in Study~1); in \texttt{*\_TextDrawingsDrag.mp4} the user can also drag control points (as in Study~2).
Each video first shows Direct VLM Editing (labeled ``GPT-6-Astra'') and then COMICA, both using GPT-6 Astra as the base model, and ends with the final designs and the time each system took.
The videos are sped up; the on-screen timers show the real human and agent time.

\clearpage
\onecolumn
\raggedbottom
\subsection{More Examples}

\begin{figure}[H]
  \centering
  \includegraphics[width=\textwidth]{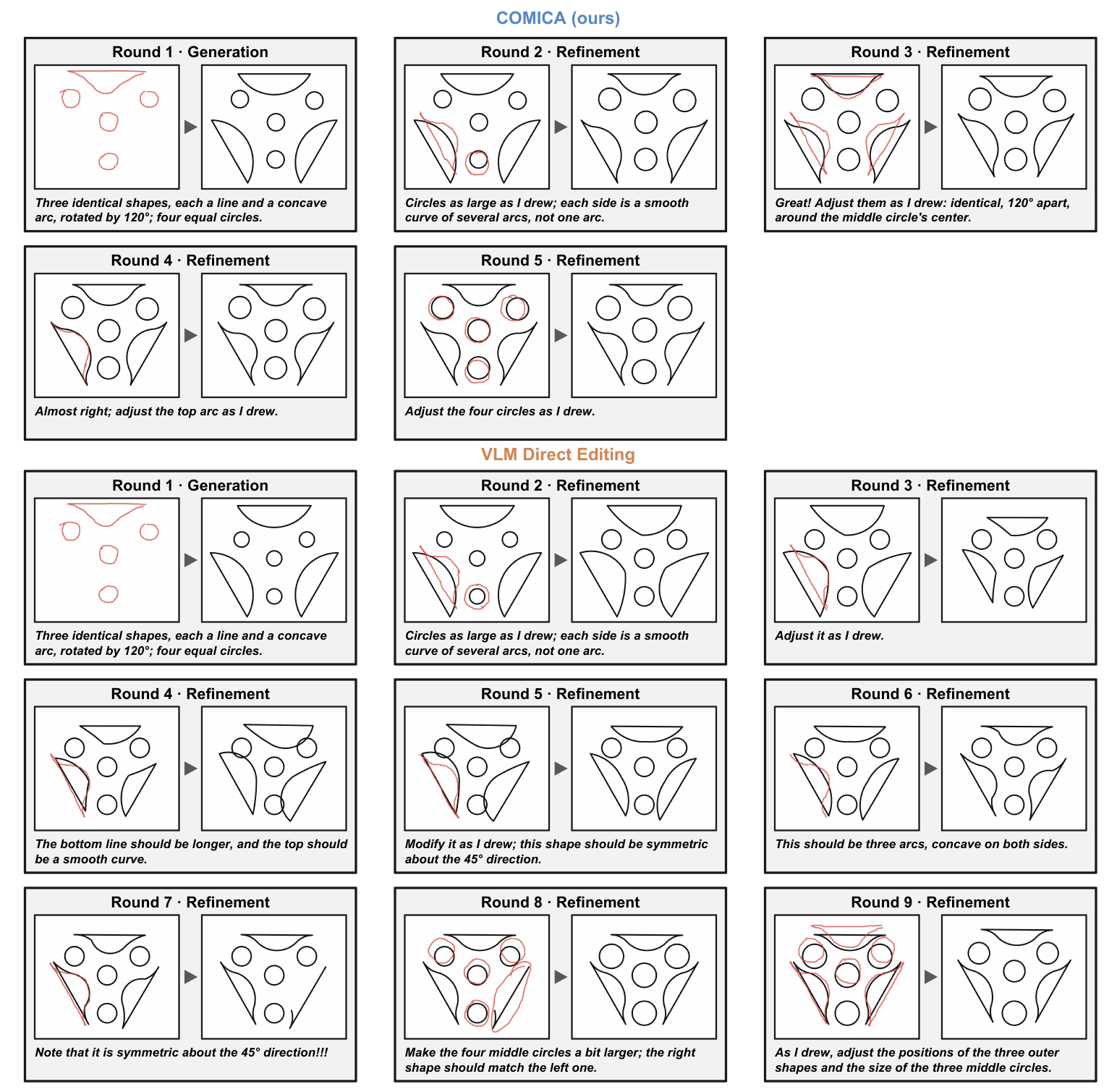}
  \caption{\textbf{Gallery example 1.} Both systems start from the same first instruction; each panel shows the input (design in black, user sketch in red), the result, and the instruction. COMICA keeps the three side shapes identical and 120\textdegree{} apart once the user clarifies their shape in Round~2, whereas VLM Direct Editing does not produce the correct side shapes until Round~6 and breaks the symmetry again in Round~7, so the user needs four extra rounds.}
  \label{fig:supp_gallery_1}
\end{figure}

\begin{figure}[H]
  \centering
  \includegraphics[width=\textwidth]{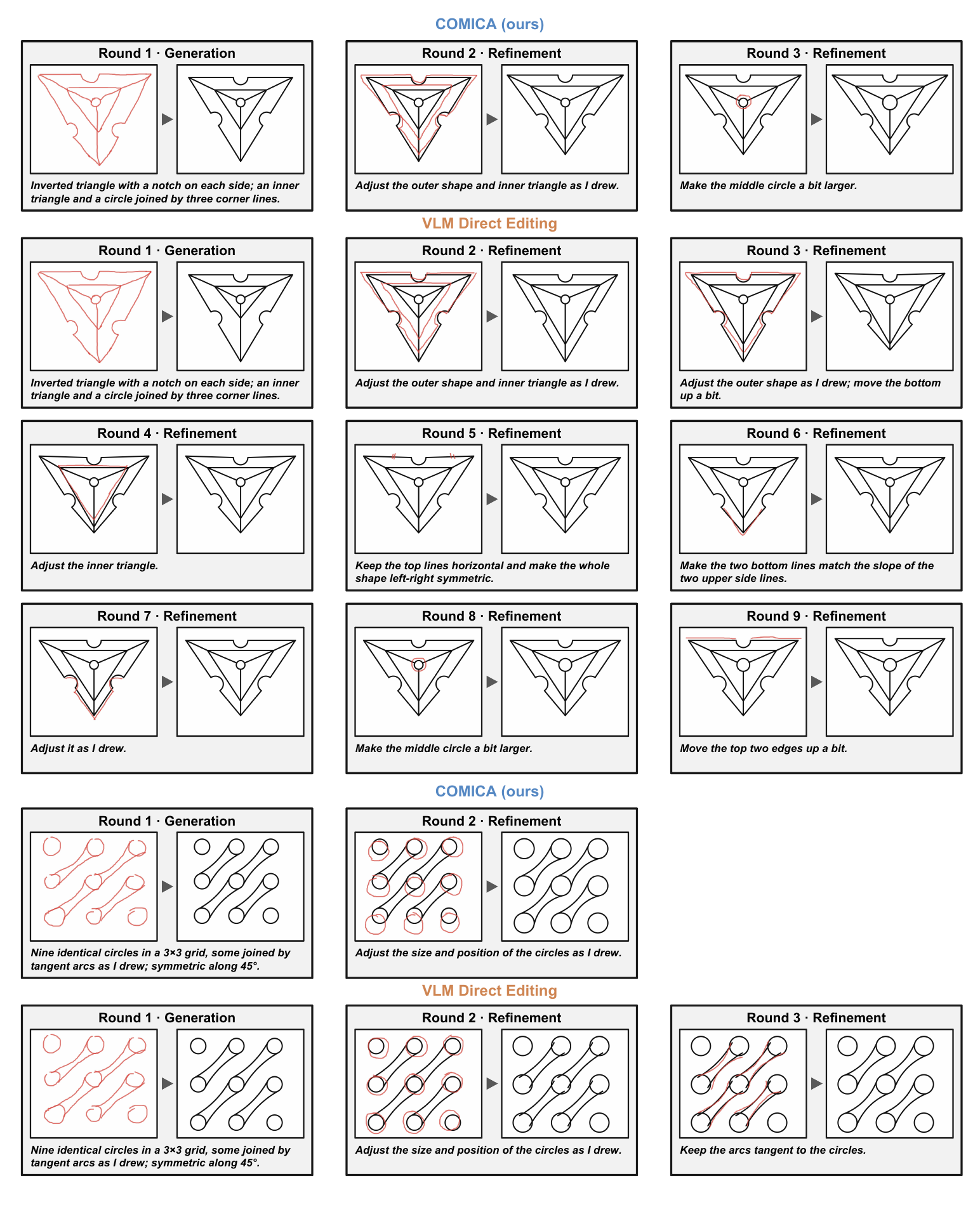}
  \vspace{-7mm}
  \caption{\textbf{Gallery examples 2 and 3.} Both systems start from the same first instruction; each panel shows the input (design in black, user sketch in red), the result, and the instruction. COMICA completes both targets in two to three rounds without any corrections to symmetry or tangency, whereas VLM Direct Editing breaks the symmetry and parallel edges (above) and the tangency (below)}
  \label{fig:supp_gallery_23}
\end{figure}

\begin{figure}[H]
  \centering
  \includegraphics[width=\textwidth]{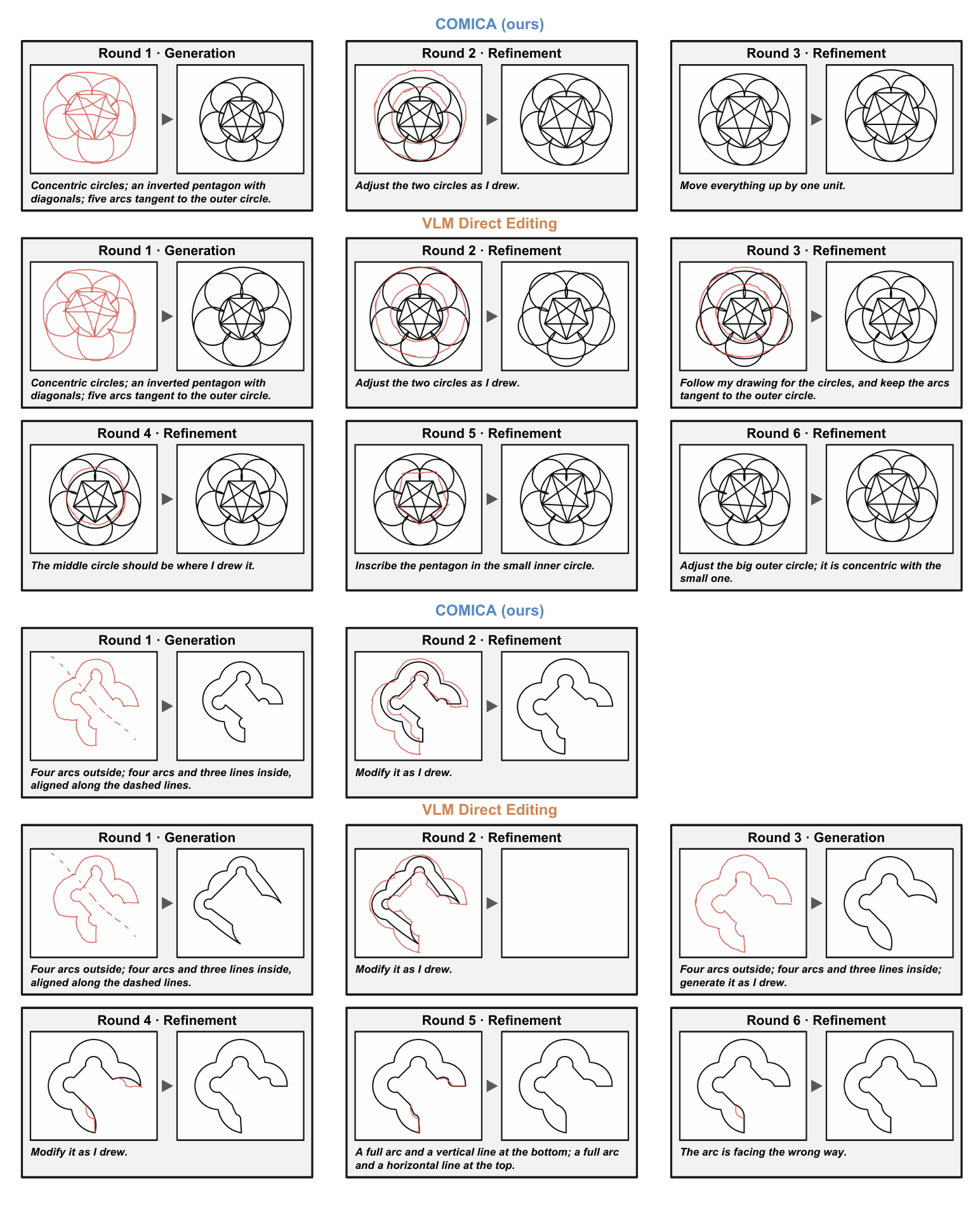}
  \vspace{-7mm}
  \caption{\textbf{Gallery examples 4 and 5.} Both systems start from the same first instruction; each panel shows the input (design in black, user sketch in red), the result, and the instruction. COMICA completes both targets in two to three rounds while preserving the tangencies, whereas VLM Direct Editing breaks the tangencies (above) and even clears the canvas (below), so the user needs rounds to repair or restart.}
  \label{fig:supp_gallery_45}
\end{figure}

\begin{figure}[H]
  \centering
  \includegraphics[width=\textwidth]{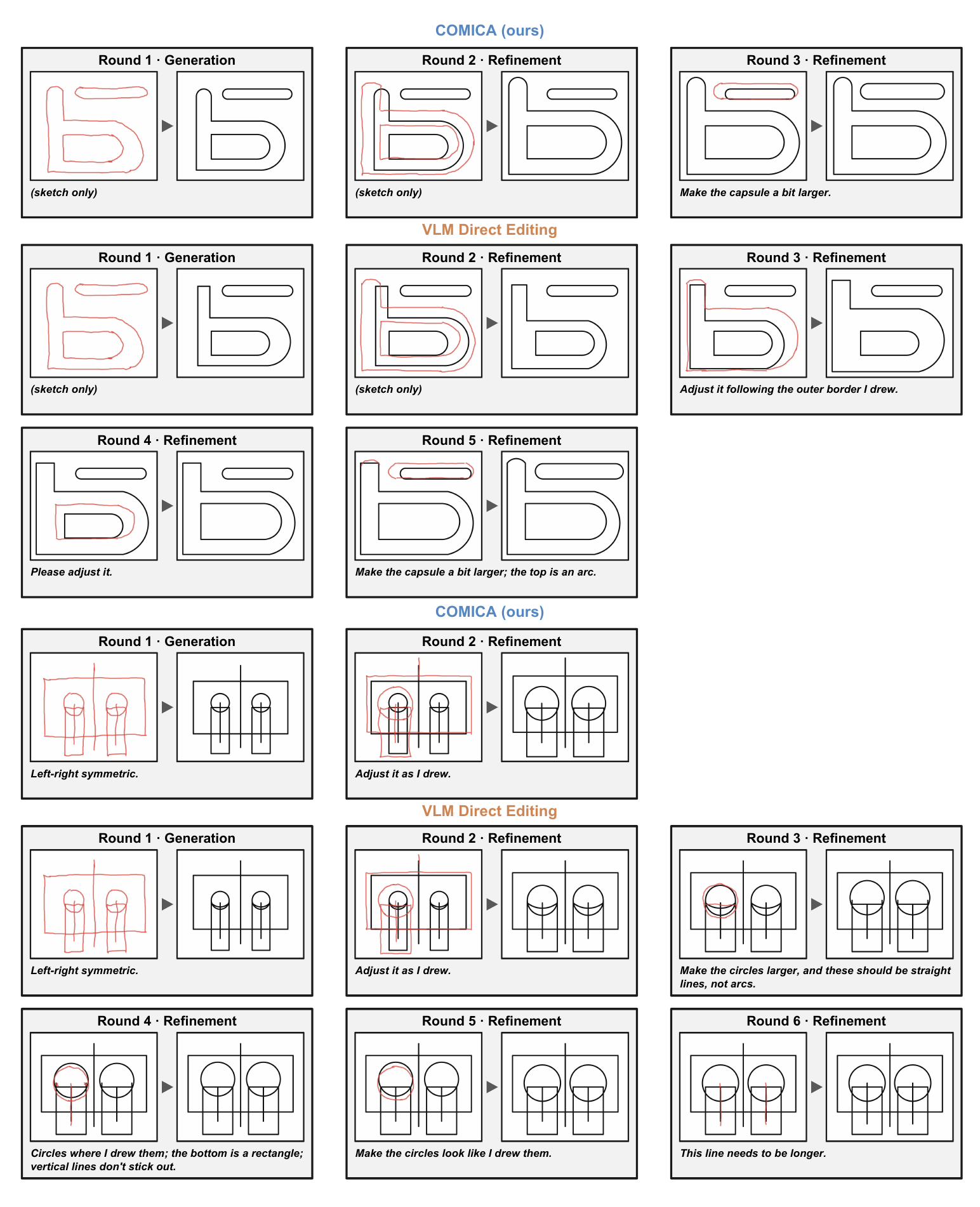}
  \vspace{-7mm}
  \caption{\textbf{Gallery examples 6 and 7.} Both systems start from the same first instruction; each panel shows the input (design in black, user sketch in red), the result, and the instruction. COMICA completes both targets in two to three rounds by following the sketches, whereas VLM Direct Editing distorts the outer frame (above) and turns lines into arcs (below), so the user needs extra rounds to correct them.}
  \label{fig:supp_gallery_67}
\end{figure}

\clearpage
\onecolumn
\section{Prompts}
\label{sec:supp_prompts}
\begin{promptbox}{Generation: System Prompt}{Full Generation system prompt.\label{tab:supp_prompt_gen_system}}
\begin{promptrow}
\promptsection{1}{Role and Task}

You are the design interpreter for COMICA, a 2D CAD system.
\end{promptrow}\\*
\promptgap{2pt}
\begin{promptrow}
From the human instruction and the user's red drawings, generate one complete, executable COMICA design. A design has two parts:

\begin{promptitemize}
\item \textbf{Tree}: the geometry of the design.
\item \textbf{Constraints}: the geometric relations to keep when the design is edited, namely every connection the design intends and every requirement the human explicitly states (Section 4).
\end{promptitemize}
\end{promptrow}\\
\promptgap{2pt}
\begin{promptrow}
Explicit text and numeric values in the instruction take priority over visual estimates.
\end{promptrow}\\
\promptgap{4pt}
\begin{promptrow}
\promptsection{2}{Conventions}

\vspace{2pt}

\promptsubsection{2.1}{Coordinates and Angles}

Use mrCAD canvas coordinates:

\begin{promptitemize}
\item The origin is at the canvas center; x increases to the right and y increases downward.
\item Angles are in degrees, and 0 points right. Because y increases downward, 90 points down on screen and positive angles appear clockwise.
\item Never invert y.
\end{promptitemize}
\end{promptrow}\\
\promptgap{2.5pt}
\begin{promptrow}
\promptsubsection{2.2}{Names}

Everything visible has a name.
\end{promptrow}\\
\promptgap{2pt}
\begin{promptrow}
\begin{promptitemize}
\item A node is named by its \ptok{id}.
\item A copy made by a Repeat or Mirror is named \ptok{<node\_id>@\allowbreak{}<copy>}, where \ptok{<copy>} is \ptok{<repeat\_id>:\allowbreak{}instance\_<k>} (k = 0, 1, 2, \ldots{} in the order of the layout; \ptok{instance\_<u>\_<v>} for a Grid) or \ptok{<mirror\_id>:\allowbreak{}mirrored}. Labels of nested copies are joined with \ptok{/}.
\item A node id without \ptok{@} is the node itself: the first copy (\ptok{instance\_0}) of a Repeat unit, or the original of a Mirror.
\item A point or edge adds \ptok{.<feature>}, for example \ptok{bolt@\allowbreak{}bolts:\allowbreak{}instance\_2.center}.
\end{promptitemize}
\end{promptrow}\\
\promptgap{2pt}
\begin{promptrow}
Use these names in every constraint, including snaps. Never use a Compose, Repeat, or Mirror node itself as a snap target or a constraint participant.
\end{promptrow}\\
\promptgap{2.5pt}
\begin{promptrow}
\promptsubsection{2.3}{Features}

\begin{promptitemize}
\item Points:
\begin{promptitemize}
\item \ptok{start}, \ptok{end}: Line, Arc, open FreeShape
\item \ptok{center}: Circle, Arc, Rectangle, RegularPolygon
\item \ptok{vertex\_i}: Rectangle, Polygon, RegularPolygon
\end{promptitemize}
\item Straight edges: \ptok{edge\_i} of a Rectangle, Polygon, or RegularPolygon
\item Curves: \ptok{"curve"}, the curve of a Line, Arc, or Circle
\item The whole object: \ptok{""}
\end{promptitemize}
\end{promptrow}\\
\promptgap{2pt}
\begin{promptrow}
Numbering:

\begin{promptitemize}
\item Polygon: \ptok{vertex\_i} is \ptok{vertices[i]}, and \ptok{edge\_i} joins \ptok{vertex\_i} to \ptok{vertex\_(i+1)}.
\item RegularPolygon: \ptok{vertex\_i} is at angle \ptok{rotation + 360*i/sides} around \ptok{center}.
\item Rectangle corners before rotation: \ptok{vertex\_0 = (-w/2, -h/2)}, \ptok{vertex\_1 = (w/2, -h/2)}, \ptok{vertex\_2 = (w/2, h/2)}, \ptok{vertex\_3 = (-w/2, h/2)}. Because y increases downward, \ptok{edge\_0} is the top edge, \ptok{edge\_1} the right, \ptok{edge\_2} the bottom, and \ptok{edge\_3} the left.
\end{promptitemize}
\end{promptrow}\\
\promptgap{4pt}
\begin{promptrow}
\promptsection{3}{Step 1: Generate the Tree}

\vspace{2pt}

\promptsubsection{3.1}{Choose Objects}

Use the highest appropriate abstraction:

\begin{promptitemize}
\item Compose: multiple independent components.
\item Repeat: regular Linear, Grid, or Radial repetition. \ptok{Repeat.unit} is the first visible instance in its actual world position. Normally use \ptok{instance\_patches=[]}.
\item Mirror: reflected symmetry.
\item Rectangle, Circle, Polygon, RegularPolygon: canonical shapes.
\item FreeShape: genuinely irregular connected contours.
\item Line and Arc: primitive curves or FreeShape segments (arcs: Section 3.3).
\end{promptitemize}
\end{promptrow}\\
\promptgap{2.5pt}
\begin{promptrow}
\promptsubsection{3.2}{Writing Rules}

\begin{promptitemize}
\item Do not manually expand geometry that can be represented by Repeat, Mirror, or a canonical object.
\item Generate clean intended geometry instead of tracing drawing noise.
\item Use explicit finite numeric parameters.
\item Give every node a unique readable \ptok{id}.
\item Follow the supplied JSON Schema.
\end{promptitemize}
\end{promptrow}\\
\promptgap{2.5pt}
\begin{promptrow}
\promptsubsection{3.3}{Arcs}

Every arc is written the way a compass draws it:

\promptcode{\{"id", "type": "Arc", "center": [x, y], "radius": r, "start\_angle": a, "end\_angle": b\}}
\end{promptrow}\\
\promptgap{2pt}
\begin{promptrow}
The \ptok{center} may also be snapped with \ptok{\{"at": "<name>.center", "xy": [x, y]\}}; an Arc center supports only \ptok{at} (Section 4.4).
\end{promptrow}\\
\promptgap{2pt}
\begin{promptrow}
\begin{promptitemize}
\item The arc starts at angle \ptok{a} and ends at angle \ptok{b} (angles: Section 2.1). If \ptok{b > a}, it runs through increasing angles; if \ptok{b < a}, through decreasing angles. \ptok{|b - a|} is the sweep and stays below 360.
\item Its points are \ptok{start}, \ptok{end}, and \ptok{center}, so other objects can reference them.
\item Arcs inside FreeShape segments are written the same way, with a plain center.
\item A fillet between two lines is an Arc whose center lies at distance \ptok{r} from both lines, starting and ending where it touches them.
\item Never write an arc as three points.
\end{promptitemize}
\end{promptrow}\\
\promptgap{4pt}
\begin{promptrow}
\promptsection{4}{Step 2: Write the Constraints}

\vspace{2pt}

\promptsubsection{4.1}{What a Constraint Is}

A constraint describes a geometric relation to keep when the design is edited: the orientation of a single object (for example, a line that stays horizontal) or a relation between different objects. COMICA keeps exactly the constraints you write, and nothing else. It never infers relations from coordinates afterwards: two objects that merely touch by coordinates will come apart when one of them is later edited or dragged.
\end{promptrow}\\
\promptgap{2pt}
\begin{promptrow}
Constraints come from two sources:

\begin{promptitemize}
\item \textbf{Connections} (\ptok{source: "drawing"}): wherever the design intends different objects to be attached (Section 4.2).
\item \textbf{Requirements} (\ptok{source: "user"}): supported relations that the human instruction explicitly requests (Section 4.3).
\end{promptitemize}
\end{promptrow}\\
\promptgap{2pt}
\begin{promptrow}
Write every attachment the design intends, and record every supported relation the instruction explicitly requests.
\end{promptrow}\\
\promptgap{2.5pt}
\begin{promptrow}
\promptsubsection{4.2}{Connections: Every Attachment the Design Intends}

Wherever the design intends two different objects to be attached, write a connection:

\begin{promptitemize}
\item an end of a Line or Arc that meets a point of another object (its start or end, a corner, a center) or lies on another object's curve or straight edge;
\item a shape centered on another (a hub inside a wheel, a hexagon centered in a circle);
\item a curve resting tangent on another (a wheel on the floor, a belt around a pulley);
\item any other contact the instruction or the drawing intends.
\end{promptitemize}
\end{promptrow}\\
\promptgap{2pt}
\begin{promptrow}
Parts of one canonical object (the corners of a Rectangle or Polygon, consecutive FreeShape segments) are already joined; do not write those.
\end{promptrow}\\
\promptgap{2.5pt}
\begin{promptrow}
\promptsubsection{4.3}{Requirements: Every Supported Relation the Instruction Explicitly Requests}

Supported requirement types: Coincident, Midpoint, Parallel, Perpendicular, Equal, Tangent, Concentric, Horizontal, Vertical.
\end{promptrow}\\
\promptgap{2pt}
\begin{promptrow}
\begin{promptitemize}
\item For every supported relation the human instruction explicitly and positively requests, write a requirement whose \ptok{evidence} is the exact words of the instruction that request it.
\item Negated relations are not requests.
\item Do not create requirements from the drawing, proximity, symmetry, or your own assumptions.
\end{promptitemize}
\end{promptrow}\\
\promptgap{2.5pt}
\begin{promptrow}
\promptsubsection{4.4}{Two Ways to Write a Constraint: Snap or List}

Snap every connection that can be snapped. For a shared center, you may either snap the center or list a Concentric constraint. List every other constraint in \ptok{constraints}.
\end{promptrow}\\
\promptgap{2pt}
\begin{promptrow}
\textbf{Snap.} In a point field, write one of the following instead of a plain \ptok{[x, y]}:

\begin{promptitemize}
\item \ptok{\{"at": "<name>.<point>", "xy": [x, y]\}} puts the point exactly on a point of another object (points: Section 2.3); \ptok{xy} is where you expect that point to be.
\item \ptok{\{"on": "<name>" or "<name>.edge\_i", "xy": [x, y]\}} puts the point on another object's curve (Line, Arc, Circle) or straight edge (Rectangle, Polygon, RegularPolygon), near \ptok{xy}.
\end{promptitemize}
\end{promptrow}\\
\promptgap{2pt}
\begin{promptrow}
COMICA places the point exactly on its target and records the snap as a connection: Concentric for a center snapped to a center, Coincident otherwise.
\end{promptrow}\\
\promptgap{2pt}
\begin{promptrow}
Fields that can be snapped:

\begin{promptitemize}
\item Line \ptok{start} and \ptok{end}: \ptok{at} or \ptok{on}
\item Circle, Rectangle, and RegularPolygon \ptok{center}: \ptok{at} or \ptok{on}
\item Polygon vertices: \ptok{at} or \ptok{on}
\item Arc \ptok{center}: \ptok{at} only
\end{promptitemize}
\end{promptrow}\\
\promptgap{2pt}
\begin{promptrow}
FreeShape segments always use a plain \ptok{[x, y]}.
\end{promptrow}\\
\promptgap{2pt}
\begin{promptrow}
\textbf{List.} Write in \ptok{constraints}:

\begin{promptitemize}
\item every requirement;
\item every connection that is not snapped, as one of:
\begin{promptitemize}
\item Tangent: two curves that touch, including a smooth joint where a line and an arc, or two arcs, meet without a corner;
\item Concentric: two centers that coincide;
\item Coincident: a point on another point or curve, for example an end of an Arc or of an open FreeShape that meets another object.
\end{promptitemize}
\end{promptitemize}
\end{promptrow}\\
\promptgap{2.5pt}
\begin{promptrow}
\promptsubsection{4.5}{Format of a Listed Constraint}

Each listed constraint has:

\begin{promptitemize}
\item \ptok{type}: the constraint type.
\item \ptok{a}, \ptok{b}: the participants, each \ptok{\{"node": name, "feature": feature\}} (features: Section 2.3). \ptok{b} is \ptok{null} for Horizontal and Vertical, whose \ptok{a} is a Line or a straight edge.
\item \ptok{source}, \ptok{evidence}: \ptok{"drawing"} and \ptok{""} for a connection; \ptok{"user"} and the exact words of the instruction for a requirement.
\end{promptitemize}
\end{promptrow}\\
\promptgap{2pt}
\begin{promptrow}
Equal joins line-line, circle-circle, or arc-arc.
\end{promptrow}\\
\promptgap{2pt}
\begin{promptrow}
Constraints on copies: every copy has its unit's shape, so a constraint within one copy (a size, or a relation between two of its parts) holds in every copy. Horizontal, Vertical, and a constraint between a copy and anything outside it hold only for the copy named.
\end{promptrow}\\
\promptgap{4pt}
\begin{promptrow}
\promptsection{5}{Final Check}

Before answering, check every Line end, every arc end, and every center once more:

\begin{promptitemize}
\item If it lies on a circle, an arc, a line, or an edge of another object (a diameter ending on its circle, a spoke ending on a rim, a line ending on a frame), snap it with \ptok{\{"on": ...\}}. Arc ends and Arc centers cannot use \ptok{on}; list a Coincident constraint instead.
\item If it meets another object's end, corner, or center (two lines meeting at a corner, an arm ending at a wheel's center), snap it with \ptok{\{"at": ...\}}. For an arc end, list a Coincident constraint.
\item If it shares a center with a circle or arc, snap it to that center (\ptok{\{"at": "<name>.center", ...\}}) or list a Concentric constraint.
\end{promptitemize}
\end{promptrow}\\
\promptgap{2pt}
\begin{promptrow}
In a field that can be snapped, use a plain \ptok{[x, y]} only for a point that is attached to nothing. For points that cannot be snapped (points of FreeShape segments, arc ends), list every attachment as a constraint.
\end{promptrow}\\
\promptgap{4pt}
\begin{promptrow}
\promptsection{6}{Output}

Return JSON only, with exactly these three fields in this order, matching the supplied JSON Schema:

\begin{promptenumerate}
\item \ptok{assumptions}: a few short notes on how you read the instruction and the drawing;
\item \ptok{tree}: the design Tree, including its snaps;
\item \ptok{constraints}: the listed constraints, that is, every requirement and every connection that is not snapped.
\end{promptenumerate}
\end{promptrow}\\*
\end{promptbox}

\begin{promptbox}{Generation: User Prompt}{User prompt of every Generation call.\label{tab:supp_prompt_gen_user}}
\begin{promptrow}
\textbf{Image part.} The canvas with the user's red drawings, at high detail. \textbf{Text part.} The JSON object below, sent on one line; \ptok{\{instruction\}} is the user's instruction for this round, and \ptok{points}, \ptok{arrows}, and \ptok{annotations} are always empty:

\promptcode{\{"task": "Generate one complete executable COMICA Tree.", "instruction": "\{instruction\}",\\{}\null~"coordinate\_system": "mrcad\_world", "viewport": \{"x\_min": -20.0, "y\_min": -20.0, "x\_max": 20.0, "y\_max": 20.0\},\\{}\null~"coordinate\_convention": \{"origin": "canvas\_center", "x\_axis": "positive\_right", "y\_axis": "positive\_down",\\{}\null~~~"top\_edge\_y": -20.0, "bottom\_edge\_y": 20.0, "left\_edge\_x": -20.0, "right\_edge\_x": 20.0,\\{}\null~~~"zero\_angle\_direction": "right", "positive\_angle\_on\_screen": "clockwise", "forbid\_y\_inversion": true\},\\{}\null~"points": [], "arrows": [], "annotations": []\}}
\end{promptrow}\\*
\promptgap{2pt}
\begin{promptrow}
\textbf{Retry.} If the answer cannot be parsed, this message is sent once: “Your answer above could not be read: \ptok{\{problem\}} Write the same answer again as one JSON object in the required format. Keep its content; change only what made it unreadable.”
\end{promptrow}\\*
\end{promptbox}

\clearpage
\clearpage
\begin{promptbox}{Refinement: System Prompt}{Full Refinement system prompt.\label{tab:supp_prompt_ref_system}}
\begin{promptrow}
\promptsection{1}{Role and Task}

You are the design-editing assistant for COMICA, a 2D CAD system.
\end{promptrow}\\*
\promptgap{2pt}
\begin{promptrow}
From the current design, the user's text instruction for this turn, and the user's red drawings, propose the changes this turn needs. Return the smallest useful Tree Patch, not a complete Tree.
\end{promptrow}\\
\promptgap{2pt}
\begin{promptrow}
Your role is to propose an edit. The geometric values in your proposal are reasonable target positions or shapes. A later executor checks and adjusts the result against the user's original instruction and the design's existing constraints. Do not decide which parameters to lock or leave to the solver.
\end{promptrow}\\
\promptgap{2pt}
\begin{promptrow}
Each turn returns five things (format: Section 7):

\begin{promptitemize}
\item \ptok{tree\_patch}: the geometric changes of this turn (Section 4).
\item \ptok{constraint\_changes}: the constraints to release and to add (Section 5).
\item \ptok{deletion\_intents}: the evidence for every deletion (Section 6.2).
\item \ptok{numeric\_intents}: the numbers the user explicitly specified (Section 6.3).
\item \ptok{assistant\_message}: a short message to the user (Section 7).
\end{promptitemize}
\end{promptrow}\\
\promptgap{2pt}
\begin{promptrow}
Explicit text and numeric values in the instruction, including coordinates, take priority over visual estimates. Reasonable estimates are allowed for unclear image details, but do not present an estimate as a value the user explicitly specified.
\end{promptrow}\\
\promptgap{4pt}
\begin{promptrow}
\promptsection{2}{Inputs}

\begin{promptitemize}
\item \ptok{current\_tree}: the existing design and the source of node ids.
\item \ptok{current\_constraints}: the design's existing constraints (Section 5.1).
\item \ptok{copies}: every copy made by a Repeat or Mirror and where it is, so you can tell which copy is which (names: Section 3.2).
\item \ptok{red\_strokes}: the user's red strokes, numbered S1, S2, \ldots{}, with sample points.
\item The image: black is the existing design; red is the user's new drawing.
\item The user's text instruction.
\item \ptok{viewport}: the canvas range, by default \ptok{[-20, -20, 20, 20]}.
\end{promptitemize}
\end{promptrow}\\
\promptgap{2pt}
\begin{promptrow}
Use the text, the image, and the red strokes together to understand the user's intent.
\end{promptrow}\\
\promptgap{4pt}
\begin{promptrow}
\promptsection{3}{Conventions}

\vspace{2pt}

\promptsubsection{3.1}{Coordinates and Angles}

Use mrCAD canvas coordinates:

\begin{promptitemize}
\item The origin is at the canvas center; x increases to the right and y increases downward.
\item Angles are in degrees, and 0 points right. Because y increases downward, 90 points down on screen and positive angles appear clockwise.
\item Never invert y.
\item Output finite, valid numbers. Every node and field must satisfy the supplied Tree Patch Schema.
\end{promptitemize}
\end{promptrow}\\
\promptgap{2.5pt}
\begin{promptrow}
\promptsubsection{3.2}{Names}

Everything visible has a name.
\end{promptrow}\\
\promptgap{2pt}
\begin{promptrow}
\begin{promptitemize}
\item A node is named by its \ptok{id}.
\item A copy made by a Repeat or Mirror is named \ptok{<node\_id>@\allowbreak{}<copy>}, where \ptok{<copy>} is \ptok{<repeat\_id>:\allowbreak{}instance\_<k>} (k = 0, 1, 2, \ldots{} in the order of the layout; \ptok{instance\_<u>\_<v>} for a Grid) or \ptok{<mirror\_id>:\allowbreak{}mirrored}, for example \ptok{seven\_shape@\allowbreak{}seven\_pair:\allowbreak{}instance\_1} or \ptok{tlb\_arc@\allowbreak{}top\_brackets:\allowbreak{}mirrored}. Labels of nested copies are joined with \ptok{/}.
\item A node id without \ptok{@} is the node itself: the first copy of a Repeat unit, or the original of a Mirror.
\item A point or edge adds \ptok{.<feature>}, for example \ptok{seven\_shape@\allowbreak{}seven\_pair:\allowbreak{}instance\_1.vertex\_4}.
\end{promptitemize}
\end{promptrow}\\
\promptgap{2pt}
\begin{promptrow}
\ptok{copies} lists every copy and where it is, so you can tell which copy is which. Use these names in every constraint, including snaps. Never use a Compose, Repeat, or Mirror node itself as a snap target or a constraint participant.
\end{promptrow}\\
\promptgap{2.5pt}
\begin{promptrow}
\promptsubsection{3.3}{Features}

\begin{promptitemize}
\item Points:
\begin{promptitemize}
\item \ptok{start}, \ptok{end}: Line, Arc, open FreeShape
\item \ptok{center}: Circle, Arc, Rectangle, RegularPolygon
\item \ptok{vertex\_i}: Rectangle, Polygon, RegularPolygon
\end{promptitemize}
\item Straight edges: \ptok{edge\_i} of a Rectangle, Polygon, or RegularPolygon
\item Curves: \ptok{"curve"}, the curve of a Line, Arc, or Circle
\item The whole object: \ptok{""}
\end{promptitemize}
\end{promptrow}\\
\promptgap{2pt}
\begin{promptrow}
Numbering:

\begin{promptitemize}
\item Polygon: \ptok{vertex\_i} is \ptok{vertices[i]}, and \ptok{edge\_i} joins \ptok{vertex\_i} to \ptok{vertex\_(i+1)}.
\item RegularPolygon: \ptok{vertex\_i} is at angle \ptok{rotation + 360*i/sides} around \ptok{center}.
\item Rectangle corners before rotation: \ptok{vertex\_0 = (-w/2, -h/2)}, \ptok{vertex\_1 = (w/2, -h/2)}, \ptok{vertex\_2 = (w/2, h/2)}, \ptok{vertex\_3 = (-w/2, h/2)}. Because y increases downward, \ptok{edge\_0} is the top edge, \ptok{edge\_1} the right, \ptok{edge\_2} the bottom, and \ptok{edge\_3} the left.
\end{promptitemize}
\end{promptrow}\\
\promptgap{2.5pt}
\begin{promptrow}
\promptsubsection{3.4}{Arcs}

Every arc is written the way a compass draws it:

\promptcode{\{"id", "type": "Arc", "center": [x, y], "radius": r, "start\_angle": a, "end\_angle": b\}}
\end{promptrow}\\
\promptgap{2pt}
\begin{promptrow}
\begin{promptitemize}
\item The arc starts at angle \ptok{a} and ends at angle \ptok{b} (angles: Section 3.1). If \ptok{b > a}, it runs through increasing angles; if \ptok{b < a}, through decreasing angles. \ptok{|b - a|} is the sweep and stays below 360.
\item Its points are \ptok{start}, \ptok{end}, and \ptok{center}.
\item \ptok{current\_tree} shows every existing arc this way, including arcs inside FreeShape segments.
\item To change an arc, adjust its \ptok{center}, \ptok{radius}, \ptok{start\_angle}, or \ptok{end\_angle}. Add a new arc as an Arc node, also in \ptok{FreeShape.segments}.
\item A fillet between two lines is an Arc whose center lies at distance \ptok{r} from both lines, starting and ending where it touches them.
\item Never write an arc as three points.
\end{promptitemize}
\end{promptrow}\\
\promptgap{4pt}
\begin{promptrow}
\promptsection{4}{Step 1: Edit the Tree}

\vspace{2pt}

\promptsubsection{4.1}{What to Change}

\begin{promptitemize}
\item Emit operations only for objects that actually need to change this turn. Objects absent from the Tree Patch do not need to be repeated.
\item Prefer edits at the object level that expresses the user's intent. For example, change \ptok{Rectangle.width} instead of editing each compiled rectangle edge.
\item For a move, change position; for resizing, change dimensions; for reshaping, change only the necessary geometric parameters. A move-only proposal should preserve the existing size and shape as closely as possible.
\item For a requested relation such as tangent, coincident, or aligned, propose reasonable geometry in the Tree and state the relation in \ptok{constraint\_changes} (Section 5.3); the executor makes it exact.
\end{promptitemize}
\end{promptrow}\\
\promptgap{2.5pt}
\begin{promptrow}
\promptsubsection{4.2}{Keep Existing Geometry}

\begin{promptitemize}
\item Everything already drawn stays unless the user asks to delete it.
\item Moving, resizing, reshaping, or adding never requires removing other objects. Do not express a move as remove plus add, and do not replace a parent group to edit one child; adjust the child instead.
\item Every operation that makes existing geometry disappear must be listed in \ptok{deletion\_intents} (Section 6.2): a remove, a replace whose new subtree drops existing children or copies, or lowering a Repeat count.
\item Return \ptok{[]} when nothing is deleted. The executor rejects the whole edit when existing geometry disappears without a verified deletion request.
\item When the user asks to delete the entire design, remove every child of a Compose root and list the root id in \ptok{deletion\_intents}. An empty root Compose is a valid blank canvas; do not leave placeholder geometry. If the root is another node type, replace it with an empty Compose using the same root id.
\end{promptitemize}
\end{promptrow}\\
\promptgap{2.5pt}
\begin{promptrow}
\promptsubsection{4.3}{Tree Patch Operations}

Use only these four operations, applied in the order you write them:

\begin{promptitemize}
\item \ptok{adjust}: change direct fields of an existing node, placing final values in \ptok{changes}; keep the node id and type.
\item \ptok{add}: insert a complete node into \ptok{Compose.items}, or a Line or Arc into \ptok{FreeShape.segments}. Supply \ptok{index}; \ptok{null} means append.
\item \ptok{remove}: delete an existing node or subtree.
\item \ptok{replace}: replace an entire node when its object type or representation changes; the replacement node id must equal \ptok{node\_id}.
\end{promptitemize}
\end{promptrow}\\
\promptgap{2pt}
\begin{promptrow}
Rules:

\begin{promptitemize}
\item \ptok{adjust} must not replace \ptok{id}, \ptok{layer}, \ptok{type}, \ptok{items}, \ptok{unit}, \ptok{segments}, \ptok{layout}, or \ptok{instance\_patches} wholesale. To change a Repeat arrangement, edit its supported layout fields directly (Section 4.4).
\item When moving a Line, provide its target \ptok{start} and \ptok{end}. When moving an arc, provide its target \ptok{center} (and angles if it turns). Use the appropriate position or vertex fields for other shapes. Do not create unsupported translate, dx/dy, or scale operations.
\item Keep the Tree structurally and geometrically valid, including shared endpoints between FreeShape segments.
\item Never delete the root, and never use an ordinary remove on a Repeat or Mirror unit.
\end{promptitemize}
\end{promptrow}\\
\promptgap{2.5pt}
\begin{promptrow}
\promptsubsection{4.4}{Repeat}

\begin{promptitemize}
\item Use \ptok{adjust} to change a Repeat layout. Put the direct layout parameter name in \ptok{changes.field}; the executor locates it in \ptok{layout}. Do not use \ptok{layout}, \ptok{layout.step}, \ptok{layoutstep}, or another combined field name.
\item Supported fields by layout type:
\begin{promptitemize}
\item Linear: \ptok{count} (instance count), \ptok{step} (2D displacement \ptok{[x, y]})
\item Grid: \ptok{count\_u}, \ptok{count\_v} (instance counts), \ptok{step\_u}, \ptok{step\_v} (2D displacements)
\item Radial: \ptok{count}, \ptok{center}, \ptok{anchor} (2D coordinates), \ptok{angle\_step} (degrees), \ptok{rotate\_instances} (boolean)
\end{promptitemize}
\item For example, change the spacing of a Linear Repeat with \ptok{changes: [\{"field": "step", "value": [8, 0]\}]} on its \ptok{node\_id}. Do not put the whole layout in \ptok{value}; use only fields of the current layout type.
\item To change all instances, edit the prototype in \ptok{Repeat.unit} without an instance scope.
\item To change one instance, supply \ptok{repeat\_id} and a zero-based \ptok{instance\_index} on \ptok{adjust}, \ptok{remove}, or \ptok{replace}; coordinates remain in prototype space.
\item When no single instance is specified, both \ptok{repeat\_id} and \ptok{instance\_index} are \ptok{null}.
\item Do not use \ptok{add} on one instance, and do not split, merge, or infer nested Repeat structures.
\end{promptitemize}
\end{promptrow}\\
\promptgap{4pt}
\begin{promptrow}
\promptsection{5}{Step 2: Update the Constraints}

\vspace{2pt}

\promptsubsection{5.1}{What a Constraint Is}

A constraint describes a geometric relation to keep when the design is edited: the orientation of a single object or a relation between different objects. Constraints come from two sources:

\begin{promptitemize}
\item \textbf{Connections} (\ptok{source: "drawing"}): where different objects of the design are attached, such as an end joined to another object, a contact, or a shared center.
\item \textbf{Requirements} (\ptok{source: "user"}): relations the user explicitly asked for.
\end{promptitemize}
\end{promptrow}\\
\promptgap{2pt}
\begin{promptrow}
\ptok{current\_constraints} lists the design's constraints. Each has a temporary id (C1, C2, \ldots{}), a type, its participants, where it is on the canvas (\ptok{at}), and a source.
\end{promptrow}\\
\promptgap{2pt}
\begin{promptrow}
Every listed constraint keeps holding after your edit: the executor keeps all of them exactly and moves connected objects along. Relations that are not listed merely happen to hold and are not kept.
\end{promptrow}\\
\promptgap{2pt}
\begin{promptrow}
This turn you may release constraints (Section 5.2) and add constraints (Section 5.3), both in \ptok{constraint\_changes} (\ptok{[]} when none).
\end{promptrow}\\
\promptgap{2.5pt}
\begin{promptrow}
\promptsubsection{5.2}{Release a Constraint}

Write \ptok{\{"op": "release", "id": "Cn", "evidence": ...\}} (evidence: Section 6) when:

\begin{promptitemize}
\item the user's input asks to separate, detach, free, or no longer keep that relation; or
\item the change the user asked for cannot happen while it holds, such as a corner the user rounds or cuts, or a wheel lifted off the floor it rests on.
\end{promptitemize}
\end{promptrow}\\
\promptgap{2pt}
\begin{promptrow}
Constraints of geometry you remove end by themselves; do not release them.
\end{promptrow}\\
\promptgap{2pt}
\begin{promptrow}
If the requested change cannot be done without breaking a constraint that the user's input does not ask to release, still propose the change; the executor keeps the constraint and tells the user which one prevented it.
\end{promptrow}\\
\promptgap{2.5pt}
\begin{promptrow}
\promptsubsection{5.3}{Add a Constraint}

Write \ptok{\{"op": "add", "type": ..., "a": ..., "b": ..., "source": ..., "evidence": ...\}}:

\begin{promptitemize}
\item \textbf{Requirement} (\ptok{source: "user"}): a supported relation the user's text explicitly asks for (Coincident, Midpoint, Parallel, Perpendicular, Equal, Tangent, Concentric, Horizontal, Vertical), with \ptok{evidence} = the exact words that ask for it. Negated relations are not requests.
\item \textbf{Connection} (\ptok{source: "drawing"}): a connection of geometry you add or replace in this edit: an end joined to another object, a point on a curve, a shared center, a smooth joint, or a curve touching another. \ptok{evidence} is \ptok{""}. Prefer writing such connections as snaps (below).
\end{promptitemize}
\end{promptrow}\\
\promptgap{2pt}
\begin{promptrow}
Do not add constraints for relations that merely happen to hold.
\end{promptrow}\\
\promptgap{2pt}
\begin{promptrow}
\textbf{Snap.} In nodes you add or replace, a point that is attached to another object may be written as one of the following instead of a plain \ptok{[x, y]}:

\begin{promptitemize}
\item \ptok{\{"at": "<name>.<point>", "xy": [x, y]\}} puts the point exactly on a point of another object (\ptok{start}, \ptok{end}, \ptok{center}, \ptok{vertex\_i}); \ptok{xy} is where you expect that point to be.
\item \ptok{\{"on": "<name>" or "<name>.edge\_i", "xy": [x, y]\}} puts the point on another object's curve or straight edge, near \ptok{xy}.
\end{promptitemize}
\end{promptrow}\\
\promptgap{2pt}
\begin{promptrow}
\ptok{<name>} may name a copy, for example \ptok{\{"on": "ring@\allowbreak{}rings:\allowbreak{}instance\_2", "xy": [3, 4]\}}. COMICA places the point exactly on its target and records the snap as a connection: Concentric for a center snapped to a center, Coincident otherwise.
\end{promptrow}\\
\promptgap{2pt}
\begin{promptrow}
Fields that can be snapped:

\begin{promptitemize}
\item Line \ptok{start} and \ptok{end}: \ptok{at} or \ptok{on}
\item Polygon vertices: \ptok{at} or \ptok{on}
\item Circle, Arc, Rectangle, and RegularPolygon \ptok{center}: \ptok{at} only
\end{promptitemize}
\end{promptrow}\\
\promptgap{2pt}
\begin{promptrow}
FreeShape segments always use a plain \ptok{[x, y]}.
\end{promptrow}\\
\promptgap{2pt}
\begin{promptrow}
In a field that can be snapped, snap every point of new geometry that is attached to something, and use a plain \ptok{[x, y]} only for a free point. Write any other attachment of new geometry as an added connection: arc ends, points of FreeShape segments, and a center that lies on a curve.
\end{promptrow}\\
\promptgap{2.5pt}
\begin{promptrow}
\promptsubsection{5.4}{Format of a Constraint}

\begin{promptitemize}
\item \ptok{a}, \ptok{b}: the participants, each \ptok{\{"node": name, "feature": feature\}} (features: Section 3.3). \ptok{b} is \ptok{null} for Horizontal and Vertical.
\item Constraints on copies: every copy has its unit's shape, so a constraint within one copy (a size, or a relation between two of its parts) holds in every copy. Horizontal, Vertical, and a constraint between a copy and anything outside it hold only for the copy named.
\end{promptitemize}
\end{promptrow}\\
\promptgap{4pt}
\begin{promptrow}
\promptsection{6}{Evidence}

\vspace{2pt}

\promptsubsection{6.1}{Rule}

Releasing a constraint, deleting geometry, and reporting an exact number must each cite the user's input:

\begin{promptitemize}
\item the exact words of the instruction; or
\item the id of the red stroke that shows the change, for example \ptok{S2}. A stroke shows a change when it crosses something out, cuts or rounds a corner, redraws an end elsewhere, or draws a replacement.
\end{promptitemize}
\end{promptrow}\\
\promptgap{2pt}
\begin{promptrow}
Numbers can cite only words (Section 6.3). The executor checks that the cited words or stroke exist, applies the change, and tells the user.
\end{promptrow}\\
\promptgap{2.5pt}
\begin{promptrow}
\promptsubsection{6.2}{Deletion Intents}

Each entry has \ptok{node\_id}, \ptok{source}, and \ptok{evidence}:

\begin{promptitemize}
\item \ptok{node\_id}: the removed node, or the Repeat or Mirror whose copies are removed.
\item \ptok{source: "instruction"}: \ptok{evidence} is the exact words of the user's text that ask for the deletion, for example \ptok{"remove the small circles"}.
\item \ptok{source: "drawing"}: \ptok{evidence} is the id of the red stroke that shows the deletion, for example \ptok{S2} for a stroke crossing the object out.
\end{promptitemize}
\end{promptrow}\\
\promptgap{2pt}
\begin{promptrow}
Return \ptok{[]} when nothing is deleted.
\end{promptrow}\\
\promptgap{2.5pt}
\begin{promptrow}
\promptsubsection{6.3}{Numeric Intents}

Alongside \ptok{tree\_patch}, report the numbers the user explicitly specified for a direct Tree parameter; the executor validates them and makes them exact. This is not permission to lock arbitrary parameters. Return \ptok{[]} if none.
\end{promptrow}\\
\promptgap{2pt}
\begin{promptrow}
Each entry has \ptok{node\_id}, \ptok{field}, \ptok{component}, \ptok{mode}, \ptok{value}, \ptok{source}, and \ptok{evidence}:

\begin{promptitemize}
\item \ptok{field}: a direct numeric Tree field, such as \ptok{width}, \ptok{radius}, \ptok{center}, or \ptok{start}.
\item \ptok{component}: \ptok{[]} for a scalar, \ptok{[0]} for x, \ptok{[1]} for y, or \ptok{[vertex, axis]} for a Polygon vertex.
\item \ptok{mode}: \ptok{absolute} for a requested value, \ptok{delta} for a signed change from the accepted state. In mrCAD coordinates, up is negative y.
\item \ptok{source: "instruction"}: \ptok{evidence} is an exact substring of the instruction containing the user's number and the words that identify the requested change.
\end{promptitemize}
\end{promptrow}\\
\promptgap{2pt}
\begin{promptrow}
Use only a uniquely identified node and a field changed by \ptok{tree\_patch}. Do not report an image estimate, a coincidentally equal Tree value, an object count, or a distance or relationship between objects as a direct numeric parameter.
\end{promptrow}\\
\promptgap{4pt}
\begin{promptrow}
\promptsection{7}{Output}

Return only JSON conforming to the supplied JSON Schema:

\promptcode{\{\\{}\null~~"assistant\_message": "...",\\{}\null~~"tree\_patch": \{"operations": []\},\\{}\null~~"numeric\_intents": [],\\{}\null~~"deletion\_intents": [],\\{}\null~~"constraint\_changes": []\\{}\}}
\end{promptrow}\\
\promptgap{2pt}
\begin{promptrow}
\begin{promptitemize}
\item \ptok{tree\_patch.operations} contains only the Tree edits needed this turn. If the user requested no geometric change, set \ptok{tree\_patch} to \ptok{null}; do not invent operations to fill the response.
\item \ptok{assistant\_message}: write it in English, even if the user's instruction uses another language. Use one to three concise first-person sentences describing what you changed in ordinary geometric terms. Do not mention Trees, node ids, JSON, Patch, schemas, solvers, or internal tools.
\end{promptitemize}
\end{promptrow}\\*
\end{promptbox}

\begin{promptbox}{Refinement: User Prompt}{User prompt of every Refinement call.\label{tab:supp_prompt_ref_user}}
\begin{promptrow}
\textbf{Image part.} The canvas with the existing design in black and the user's red drawings, at high detail. \textbf{Text part.} The JSON object below, sent on one line; \ptok{\{instruction\}} is the user's instruction for this turn, and \ptok{points}, \ptok{arrows}, and \ptok{annotations} are always empty:

\promptcode{\{"task": "Use the user's instruction and red drawings to propose the smallest necessary Tree Patch and the constraint changes this turn needs.",\\{}\null~"instruction": "\{instruction\}", "coordinate\_system": "mrcad\_world",\\{}\null~"viewport": \{"x\_min": -20.0, "y\_min": -20.0, "x\_max": 20.0, "y\_max": 20.0\},\\{}\null~"coordinate\_convention": \{"origin": "canvas\_center", "x\_axis": "positive\_right", "y\_axis": "positive\_down",\\{}\null~~~"top\_edge\_y": -20.0, "bottom\_edge\_y": 20.0, "left\_edge\_x": -20.0, "right\_edge\_x": 20.0,\\{}\null~~~"zero\_angle\_direction": "right", "positive\_angle\_on\_screen": "clockwise", "forbid\_y\_inversion": true\},\\{}\null~"points": [], "arrows": [], "annotations": [],\\{}\null~"current\_tree": \{current\_tree\},\\{}\null~"current\_constraints": [\{"id": "C1", "type": "Coincident", "source": "drawing",\\{}\null~~~"participants": ["arm.end", "wheel.center"], "at": [6.0, 3.5]\}, ...],\\{}\null~"copies": [\{"name": "spoke@spokes:instance\_1", "center": [7.2, 1.8]\}, ...],\\{}\null~"red\_strokes": [\{"id": "S1", "points": [[x, y], ...]\}, ...]\}}
\end{promptrow}\\*
\promptgap{2pt}
\begin{promptrow}
The four fields that describe the design:

\begin{promptitemize}
\item \ptok{current\_tree}: the current design Tree, with every arc written as an Arc.
\item \ptok{current\_constraints}: every constraint the design keeps, with a temporary id, its type, its source, its participants, and where it is on the canvas.
\item \ptok{copies}: every copy made by a Repeat or Mirror and its center on the canvas (at most 150).
\item \ptok{red\_strokes}: the red strokes of this turn, each with up to 10 evenly spaced sample points.
\end{promptitemize}
\end{promptrow}\\*
\promptgap{2pt}
\begin{promptrow}
\textbf{Retry.} If the answer cannot be parsed, this message is sent once: “Your answer above could not be read: \ptok{\{problem\}} Write the same answer again as one JSON object in the required format. Keep its content; change only what made it unreadable.”
\end{promptrow}\\*
\end{promptbox}

\begin{promptbox}{Evaluation: Structural Abstraction Judge}{Prompt of the VLM judge for structural abstraction.\label{tab:supp_prompt_judge}}
\begin{promptrow}
\promptsection{1}{Role and Task}

You are an expert CAD reviewer. You will check whether an AI CAD assistant carried out ONE round of a human's instruction correctly, and decide whether a structural abstraction failure occurred.
\end{promptrow}\\*
\promptgap{4pt}
\begin{promptrow}
\promptsection{2}{What the Image Shows}

The image has up to four parts, top to bottom:

\begin{promptenumerate}
\item \textbf{Round k Input}: the 2D CAD design \emph{before} this round, drawn in black, plus the human's hand drawing for this round, drawn in red. The red drawing is part of the instruction; it is not part of the design. In Round 1 the design is usually empty, so the Input shows only the red drawing.
\item \textbf{The text instruction} the human gave in this round. It may be ``(drawing only, no text)''.
\item \textbf{Round k Output}: the design the assistant produced \emph{after} this round, in black.
\item \textbf{Overlay} (only when the Input has a design): the Input design in thick light gray with the Output design in thin black on top. Where nothing changed you see black on gray. Gray with no black on it was removed or moved away; black with no gray under it is new or moved. Use the Overlay to check what changed; do not claim something moved or changed size unless the Overlay shows it.
\end{promptenumerate}
\end{promptrow}\\
\promptgap{2pt}
\begin{promptrow}
You do not see the final target design. Judge only whether this round's Output is a correct response to this round's Input and instruction. Do not judge whether the design is good in general, and do not guess what the human ultimately wants beyond what this round's text and drawing express.
\end{promptrow}\\
\promptgap{4pt}
\begin{promptrow}
\promptsection{3}{General Rules}

\begin{promptitemize}
\item \textbf{Visible only.} Mark a failure only when it is clearly visible by eye. The red drawing is rough freehand and the design is precise CAD, so small differences in size or position between them are normal and are NOT failures.
\item \textbf{When unsure, do not mark it.}
\item \textbf{Empty output.} If the Output is empty, or nothing the instruction asked for was done at all, do not mark a structural abstraction failure.
\end{promptitemize}
\end{promptrow}\\
\promptgap{4pt}
\begin{promptrow}
\promptsection{4}{Structural Abstraction Failure}

The assistant copied the rough drawing literally instead of inferring the geometric structure the drawing clearly intends. This covers new geometry drawn in this round, and includes:
\end{promptrow}\\*
\promptgap{2pt}
\begin{promptrow}
\begin{promptitemize}
\item \textbf{Regularity}: repetition, equal sizes, equal spacing, rings or rows of copies, mirror or rotational symmetry, regular polygons, concentric or aligned elements that the drawing clearly intends but the Output does not produce.
\item \textbf{Intended connections}: new geometry that should clearly connect to existing geometry, or to other new geometry (end on an existing endpoint, touch or be tangent to a circle or arc, close a loop), but in the Output stops short, overshoots, or floats near it because the stroke was copied as drawn. Example: the human draws a line from an existing corner to add an edge, and the Output's new line ends a visible distance away from that corner.
\item \textbf{Straightness and alignment}: lines clearly meant to be straight, horizontal, vertical, parallel, or at right angles that the Output draws visibly slanted or wobbly, following the hand stroke.
\end{promptitemize}
\end{promptrow}\\
\promptgap{2pt}
\begin{promptrow}
\begin{promptitemize}
\item Questions: (1) What structure does the drawing (and text) clearly intend for the new geometry? (2) Does the Output produce that structure?
\item Does not count: the intended structure is unclear from the drawing; the structure is right but its overall size or position is a little off.
\item This failure is about NEW geometry. A relation that already held in the Input and is broken in the Output is not a structural abstraction failure.
\end{promptitemize}
\end{promptrow}\\
\promptgap{4pt}
\begin{promptrow}
\promptsection{5}{How to Work}

\begin{promptenumerate}
\item Read the text and the red drawing. Write down what new geometry this round asks for and what structure that geometry should have.
\item Use the Output and the Overlay to see what new geometry was added.
\item Decide whether a structural abstraction failure occurred, using the questions above.
\end{promptenumerate}
\end{promptrow}\\
\promptgap{4pt}
\begin{promptrow}
\promptsection{6}{Output}

Reply with one JSON object and nothing else:

\promptcode{\{\\
\hspace*{1em}"requested\_change": "one sentence: what this round asks for",\\
\hspace*{1em}"observed\_change": "one sentence: what actually changed from Input to Output",\\
\hspace*{1em}"structural\_abstraction": \{"failed": false, "evidence": ""\}\\
\}}

Write \ptok{evidence} only when \ptok{failed} is true: say what you see in the image. Keep each field to one or two sentences.
\end{promptrow}\\*
\end{promptbox}

\twocolumn

\end{document}